\pdfoutput=1
\documentclass[journal]{IEEEtran}

\usepackage{amsmath,amssymb,amsfonts}
\usepackage{booktabs}
\usepackage{multirow}
\usepackage{tabularx}
\usepackage{graphicx}
\usepackage{cite}
\usepackage{stfloats}
\usepackage{placeins}
\usepackage{xcolor}
\usepackage{xurl}
\usepackage[ruled,vlined]{algorithm2e}
\usepackage{listings}
\usepackage[hidelinks,hypertexnames=false]{hyperref}
\usepackage{orcidlink}

\newcommand{\method}{ERA-Rail}

\begin{document}

\title{ERA-Rail: Training-Free Rail-Surface Defect Segmentation with Independent Region Decoding and Conservative Selection}

\author{Yu~Fang\,\orcidlink{0000-0001-8664-4816},
        Pan~Tao\,\orcidlink{0009-0002-3203-761X},
        Tianrui~Li\,\orcidlink{0000-0001-7780-104X},
        Fan~Min\,\orcidlink{0000-0002-3290-1036},
        and~Xin~Wang\,\orcidlink{0000-0002-4688-2948}%
\thanks{This work was supported in part by the National Natural Science Foundation of China under Grant U2468207, in part by the Sichuan Science and Technology Program under Grant 2024NSFTD0036, and in part by the Fundamental Research Funds for the Central Universities under Grant 2682026ZT007. \textit{(Corresponding authors: Yu Fang; Tianrui Li.)}}%
\thanks{Yu Fang is with the School of Computer Science and Software Engineering, Southwest Petroleum University, Chengdu 610500, China, and also with the School of Computing and Artificial Intelligence, Southwest Jiaotong University, Chengdu 611756, China (e-mail: fangyu@swpu.edu.cn).}%
\thanks{Pan Tao is with the West China School of Medicine, Sichuan University, Chengdu 610041, China (e-mail: taopan\_mail@163.com).}%
\thanks{Tianrui Li is with the School of Computing and Artificial Intelligence, Southwest Jiaotong University, Chengdu 611756, China, and also with the Sichuan-Chongqing Joint Key Laboratory of Digital Transportation, Chengdu 611756, China (e-mail: trli@swjtu.edu.cn).}%
\thanks{Fan Min and Xin Wang are with the School of Computer Science and Software Engineering, Southwest Petroleum University, Chengdu 610500, China (e-mail: minfan@swpu.edu.cn; xinwang@swpu.edu.cn).}}

\maketitle

\begin{abstract}
Pixel-level segmentation delineates rail-surface defects after frame-level screening to estimate damage extent and monitor deterioration. Supervised models excel under matched conditions, yet adapting them to new defect definitions or imaging setups requires fresh annotation and retraining. Frozen foundation models avoid task-specific training, though their masks remain sensitive to prompt placement, reflections, and image geometry. Local crops magnify small defects but risk clipping targets or admitting clutter, making candidate selection central. We present \method{}, a training-free evidence-aware region assessment framework combining independent multi-scale region decoding with source-aware conservative selection. Frozen contrastive language-image pretraining retrieval and three-tier vision--language reasoning configure query analysis and log each decision. Query saliency and evidence contrast then propose geometry-adaptive regions, which the frozen Segment Anything Model 2 decodes separately. A deterministic selector replaces the whole-image anchor only when a local candidate group clears source-specific structural checks and an agreement margin. Across five pixel-annotated test sets (222 queries, with 47 box-only queries evaluated separately), \method{} reaches 0.4460 Dice and 0.6106 precision, improving by +0.0241 Dice and +0.0646 precision over its anchor, outperforming advanced training-free methods, and exceeding Matcher by +0.1448 precision at comparable Dice. Controlled replays confirm that anchor-centred refinement drives most gains, while evidence contrast provides auxiliary recoveries.
\end{abstract}


\section{Introduction}
\label{sec:introduction}

\IEEEPARstart{R}{ail-surface} defects such as cracks, peeling, spalling, corrugation, and material loss can grow into severe structural hazards if they go undetected, making routine surface inspection essential to preventive railway maintenance. Computer vision now underpins automated railway monitoring, with track inspection standing closest to large-scale deployment~\cite{alif2026railwaycv}. Whereas frame-level detection flags suspicious frames for screening, pixel-level segmentation operates on those flagged frames to delineate the damaged area itself, allowing engineers to gauge defect extent, track progression across passes, and separate genuine damage from benign rail texture.

Obtaining accurate pixel masks from real track imagery remains challenging. A defect often occupies a tiny fraction of a high-resolution frame and shows weak contrast against a polished rail head, while reflections, oil stains, rust, rail joints, rolling marks, and ballast clutter all mimic damage~\cite{zhang2018automatic,8424494,niu2020stereo}. Image geometry also varies widely across acquisition systems: the Rail Surface Discrete Defects (RSDDs) dataset~\cite{gan2017hierarchical} captures narrow rail strips, whereas Rail400 contains large scenes with heterogeneous spatial layout~\cite{fang2025pdsam}. A localization heuristic tuned for one geometry easily misses small defects or admits excessive background in another.

Supervised convolutional and transformer networks learn rail-specific representations from annotated masks or boxes~\cite{gibert2017deep,ni2021detection,guo2024railformer,si2024railstrans}, and deep detectors already operate on component-level tasks such as foreign-object detection on high-speed trains~\cite{lin2026foreign}. When deployment conditions match the training set, these models achieve high accuracy. Shifting to a new defect taxonomy, camera setup, or operating corridor, however, demands renewed labelling and retraining.

Promptable foundation models such as the Segment Anything Model (SAM) and Segment Anything Model 2 (SAM2) decouple mask prediction from task-specific training by turning point or box prompts into masks with a frozen decoder~\cite{kirillov2023segment,ravi2024sam2}. Because every output is conditioned on the supplied prompt, prompt placement determines what gets segmented: a point slightly off a small defect diverts the decoder, and a loose box draws in surrounding rail head. Moreover, a defect coordinate from one image rarely transfers cleanly to another image captured at a different scale or position.

Retrieval and multimodal reasoning complement low-level image saliency. Retrieving an annotated exemplar gives a visual reference for uncommon damage, and a vision--language model (VLM) can describe defect appearance and judge whether that reference makes conceptual sense~\cite{qi2024rora,wang2025multimodal}. Exact localization still depends on the query image itself, since similar defects occur at different coordinates and an accurate semantic description can accompany a noisy predicted box. In our design, semantic reasoning therefore configures query analysis and logs an inspection record, while all segmentation prompts are generated directly in query-image coordinates.

Relying on a single spatial hypothesis exposes the decoder to context and framing errors. A whole-image point preserves global context but can be pulled off target by specular reflections; a tight local crop magnifies small defects but risks truncating them against an artificial border. Merging prompts or unioning masks improves recall at the expense of false positives and lost boundary provenance. Keeping candidate hypotheses separate until a final selection step reconciles these trade-offs: each chosen mask traces cleanly back to a single prompt, crop, and decoder call.

To put this idea into practice, we propose \method{} (Evidence-Aware Region Assessment for rail inspection), a training-free inference pipeline built exclusively from frozen Contrastive Language--Image Pretraining (CLIP)~\cite{clip}, VLM, and SAM2 weights together with a non-parametric evidence bank and rules fixed prior to evaluation. The bank stores reusable annotated examples, representing each pixel mask by its minimum bounding box while accepting native box labels directly. Given a query image, frozen CLIP retrieves top visual references, and a three-tier routing step decides whether to bypass the VLM, run evidence-conditioned reasoning, or fall back to query-only reasoning. The resulting semantic state sets a conservative saliency operator and logs the route, schema validity, conceptual and coordinate judgements, policy, and audit box.

Spatial proposals are then formed in query-image coordinates from two complementary sources. First, a reflection-aware saliency operator produces candidate zero, an immutable whole-image anchor. Second, frozen-CLIP feature contrast between retrieved defect crops and their surrounding backgrounds proposes additional evidence-aware centres. From these centres, a geometry-adaptive planner builds multi-scale local crops, and frozen SAM2 decodes every item independently before restoring each mask to full-image coordinates.

A deterministic, fail-closed selector picks the final mask. To qualify, a local mask must contain its positive point inside a dominant foreground component, stay clear of artificial crop borders, agree with independently decoded masks at other scales, and meet source- and geometry-specific area bounds. Evidence-contrast candidates face stricter eligibility checks than anchor-centred refinements, requiring the top contrast centre and a validated Tier~1 or Tier~2 route. The selector replaces candidate zero only when a certified local group clears a fixed consensus margin; otherwise, it falls back to the whole-image anchor.

We evaluate the frozen pipeline on the complete official test partitions of five pixel-annotated rail datasets and two box-only collections (269 queries in total). On the pixel-annotated benchmarks, \method{} clearly surpasses Neighbour-Aware CLIP (NACLIP)~\cite{hajimiri2025naclip}, Personalize SAM (PerSAM)~\cite{zhang2024persam}, and Segment Any Anomaly+ (SAA+)~\cite{cao2023saa}, achieves Dice overlap statistically comparable to Matcher~\cite{liu2024matcher} under paired query resampling, and operates at higher precision with lower recall. It also improves both overlap and precision over its own whole-image anchor. Controlled replays show that anchor-centred multi-scale refinement drives most of this gain, with evidence contrast acting as an auxiliary route; supplementary deduplication, same-source holdout, and online-routing checks further pinpoint sensitivities in reference matching, small-target localization, and zero-lookahead threshold deployment. Supervised benchmarks (Prompt-Driven SAM, PDSAM~\cite{fang2025pdsam}, and learned-box SAM) establish the accuracy ceiling available from rail-specific proposal training, while the 47 box-only queries verify that the same evidence interface operates on native box annotations.

Our main contributions are threefold:
\begin{itemize}
    \item Source-aware conservative selection: We formulate a deterministic fail-closed selection rule over independently decoded rail-defect masks. A local candidate group replaces the whole-image anchor only after clearing a source-specific certificate covering component structure, crop boundaries, cross-scale consensus, rail geometry, and reasoning-record integrity, together with a fixed agreement margin.
    \item Geometry-adaptive independent region inference: We generate multi-scale local regions tailored to both narrow rail strips and large square frames from query saliency and evidence-contrast centres. Decoding each crop separately with frozen SAM2 avoids mask-fusion artefacts and keeps every selected boundary traceable to a single prompt, crop, and decoder call.
    \item Evidence-guided query-space localization: We couple frozen CLIP retrieval and three-tier VLM reasoning with query-space localization, using semantic outputs to configure saliency and validate eligibility while proposing auxiliary centres through positive-minus-background feature contrast under stricter acceptance criteria.
\end{itemize}

The remainder of this paper is organized as follows. Section~\ref{sec:related} reviews related work, Section~\ref{sec:method} details the \method{} framework, and Section~\ref{sec:experiments} describes the datasets, baselines, and evaluation protocol. Section~\ref{sec:results} analyses the experimental findings, Section~\ref{sec:discussion} examines practical trade-offs and limitations, and Section~\ref{sec:conclusion} concludes the study.

\section{Related Work}
\label{sec:related}

\subsection{Rail-Surface Defect Inspection}

Automated rail inspection has evolved from handcrafted curvature, edge, and texture descriptors to deep detection and segmentation architectures~\cite{zhang2018automatic,gan2017hierarchical,8424494,gibert2017deep,ni2021detection}. General dense-prediction backbones such as U-Net, fully convolutional networks (FCN), DeepLabV3+, and lightweight mobile networks remain standard starting points~\cite{ronneberger2015u,Evan2017FCN,Chen2018ECCV,Howard2019ICCV}, while recent rail-focused networks incorporate stereoscopic saliency, adaptive graph reasoning, multi-scale fusion, or transformers to preserve faint and elongated defects~\cite{niu2020stereo,niu2021apgv,guo2024railformer,si2024railstrans}. Almost all of these models rely on task-specific supervised training with pixel-level annotations.

PDSAM bridges supervised detection and foundation-model segmentation by training a rail-specific detector to generate bounding-box prompts for frozen SAM~\cite{fang2025pdsam}. Its gains show how heavily segmentation accuracy depends on prompt quality even with a strong general decoder. \method{} explores the complementary training-free regime, replacing learned proposal networks with deterministic multi-hypothesis generation and conservative selection over frozen models.

\subsection{Promptable and Language-Conditioned Segmentation}

SAM established a unified segmentation interface for point, box, and mask prompts, which SAM2 extended across images and video~\cite{kirillov2023segment,ravi2024sam2}. Subsequent variants such as FastSAM and HQ-SAM target speed and finer boundary fidelity~\cite{zhao2023fast,ke2024segment}. Across all of these promptable decoders, segmenting a small rail defect still hinges on placing an accurate prompt on the target.

One-shot reference-conditioned methods offer a direct way to reuse visual examples without retraining. PerSAM extracts positive and negative location priors from a single image--mask pair, whereas Matcher pairs off-the-shelf dense feature matching with SAM prompts from an in-context exemplar~\cite{zhang2024persam,liu2024matcher}. When scale, lighting, or camera geometry shift between exemplar and query, however, transferring reference priors directly becomes brittle. \method{} instead draws from a heterogeneous evidence bank, keeps exemplar boxes strictly as audit metadata, and validates every query-space mask before permitting a local candidate to replace the whole-image anchor.

Language-grounded detectors such as Grounding DINO and YOLO-World map open-vocabulary phrases to bounding boxes~\cite{liu2023grounding,Cheng2024YOLOWorld}, while LISA connects multimodal language reasoning directly to mask decoding through a learned segmentation token~\cite{lai2024lisa}. Both families train grounding interfaces on task-oriented data. By contrast, \method{} keeps its VLM frozen, using structured outputs to set the saliency state and verify route integrity while verifying independently decoded query-space masks through cross-scale agreement.

\subsection{Training-Free and Vision--Language Anomaly Segmentation}

Industrial anomaly segmentation reduces label demand along several distinct regimes. PatchCore stores normal patch embeddings, WinCLIP pairs frozen CLIP with compositional text and multi-scale visual prompts, and AnomalyCLIP learns object-agnostic abnormality prompts on auxiliary data~\cite{roth2022towards,jeong2023winclip,zhou2024anomalyclip}. It is useful to separate target-category zero-shot transfer from strictly training-free inference: a zero-shot detector may still train prompts, adapters, or instruction-tuned modules on auxiliary datasets.

A narrower training-free family updates no parameters downstream. SAA+ combines language-grounded regions with SAM and hybrid prompt regularization~\cite{cao2023saa} (the released implementation used in our comparisons), and the same authors later introduced AnomalyVLM to tailor VLMs with hybrid prompts built from product inspection standards~\cite{cao2025anomalyvlm}. Other non-parametric methods rely on normality or rarity across reference sets: MuSc scores unlabeled queries mutually without text prompts~\cite{li2024musc}, AnomalyDINO and UniVAD match query patches or components against small normal-reference pools with frozen vision features~\cite{damm2025anomalydino,gu2025univad}, RareCLIP maintains an online prototype memory for sequential rarity scoring~\cite{he2025rareclip}, and recent challenge benchmarks tackle illumination and acquisition shifts using a single class-agnostic DINOv3 memory bank~\cite{roming2026superadd}. In contrast, \method{} retrieves positive defect exemplars directly to guide candidate contrast.

Dense open-vocabulary segmentation with frozen vision--language encoders depends heavily on spatial alignment. SCLIP restructures CLIP self-attention to curb localization drift, ProxyCLIP transfers spatial correspondence from a frozen vision backbone, NACLIP emphasizes local patch neighbourhoods, and DIH-CLIP selects complementary attention heads~\cite{wang2024sclip,lan2024proxyclip,hajimiri2025naclip,duan2025dihclip}. Whereas these approaches output dense class-conditioned score maps, \method{} converts retrieved defect evidence into discrete, independently decoded masks governed by explicit acceptance checks.

Finally, Anomaly-OV takes an instruction-tuning route, fine-tuning a specialist multimodal model because general-purpose VLMs can overlook fine defects~\cite{xu2025anomalyov}. \method{} remains fully frozen, relying on multi-scale query hypotheses and fail-closed selection so that retrieved evidence alters the output only when structural agreement supports it.

\subsection{Retrieval-Grounded Multimodal Reasoning}

Retrieval-augmented generation grounds model outputs in external examples and preserves links back to the supporting references~\cite{fan2024survey,qi2024rora}, a principle increasingly extended to multimodal visual reasoning~\cite{wang2025multimodal}. In pixel segmentation, visual similarity signals semantic correspondence, while spatial validity must still be settled on the query image. \method{} separates these two roles cleanly: retrieval provides reference appearance and feature contrast, tiered reasoning logs a normalized semantic state, and cross-scale mask consensus governs final selection in query coordinates.

\begin{figure*}[!t]
\centering
\includegraphics[width=0.71\textwidth]{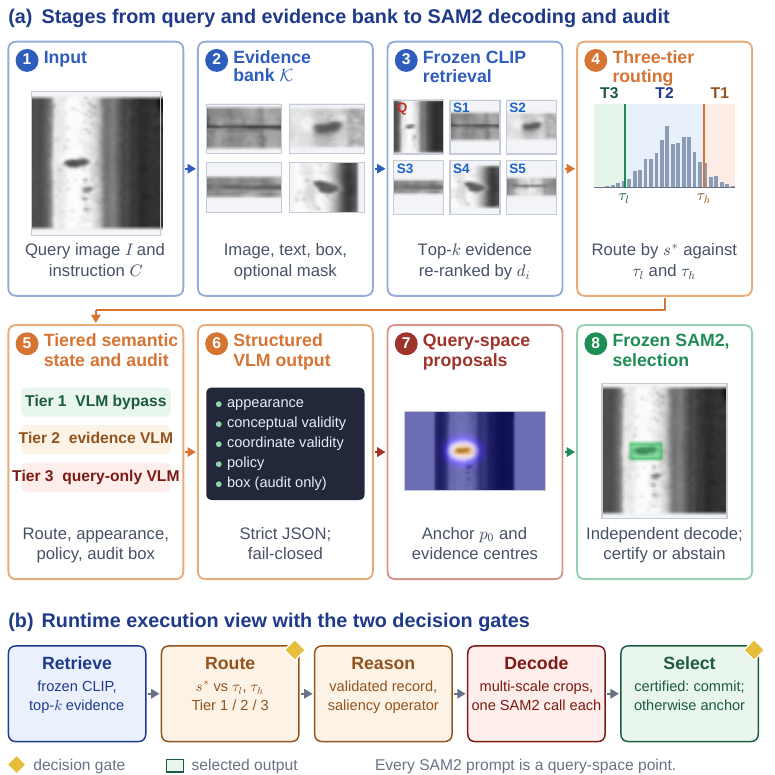}
\caption{Overall training-free \method{} inference pipeline. (a)~Eight processing stages from frozen visual encoding (blue) through semantic routing (orange) to query-space decoding and selection (red/green). (b)~Runtime execution across the two decision gates (diamonds).}
\label{fig:pipeline}
\end{figure*}

\section{Methodology}
\label{sec:method}

\begin{figure*}[!t]
\centering
\includegraphics[width=0.71\textwidth]{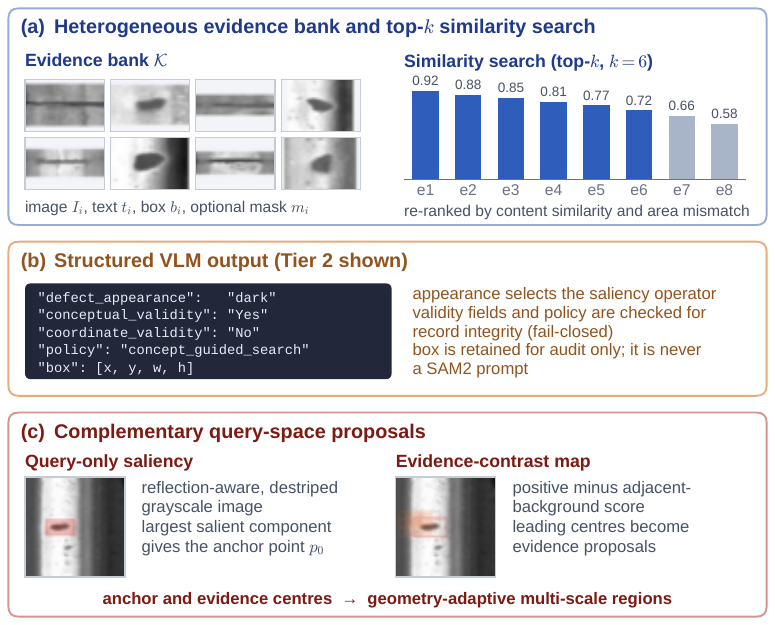}
\caption{Candidate generation in \method{}. (a)~Heterogeneous evidence bank and top-$k$ similarity retrieval. (b)~Tier~2 structured VLM output fields (audit box only). (c)~Query-saliency and evidence-contrast proposals.}
\label{fig:selector_gen}
\end{figure*}

Fig.~\ref{fig:pipeline} illustrates the \method{} inference pipeline. Retrieval and tiered multimodal reasoning first establish an effective saliency operator and a structured semantic state. Query saliency and evidence contrast then generate complementary spatial hypotheses in query-image coordinates, which frozen SAM2 decodes independently. Finally, a source-aware deterministic selector either commits one certified local mask or retains the whole-image anchor (candidate zero). In Fig.~\ref{fig:pipeline}(a), the eight stages move from frozen visual encoding (blue) through semantic routing (orange) to candidate generation and selection (red and green). Fig.~\ref{fig:pipeline}(b) shows the two runtime decision gates: the routing gate assigns each query to a single tier based on its retrieval score $s^{*}$, and the selection gate chooses between a certified local candidate and candidate zero. Between these gates, the VLM output is checked for schema and route consistency, the saliency operator is set from the recorded appearance, and every SAM2 prompt is placed in query coordinates so that masks remain separate and traceable. Figs.~\ref{fig:selector_gen} and~\ref{fig:selector_decode} detail candidate generation and selection; numerical settings for all stages are summarized in Section~\ref{sec:experiments} (Table~\ref{tab:hyperparams}).

\subsection{Problem Definition and Training-Free Scope}

Let $I\in\mathbb{R}^{H\times W\times3}$ denote a rail image, $C$ an inspection instruction, and $\mathcal{K}$ a non-parametric evidence bank. Inference relies solely on three frozen neural components: the CLIP encoder $f=(f_v,f_t)$, the VLM $\Phi$, and the SAM2 decoder $\Psi$. Retrieval yields an ordered evidence set $\mathcal{E}_k$, and tiered reasoning produces a semantic state $h$ recording the assigned route, defect appearance, validation flags, policy, and reference box. Deterministic query and evidence operators extract proposal centres, which a geometry planner expands into work items $\mathcal{P}$; frozen SAM2 decodes each item $r\in\mathcal{P}$ into a full-image mask $M_r$. Overall inference proceeds in five stages:
\begin{subequations}\label{eq:problem}
\begin{align}
    \mathcal{E}_k
    &=\mathcal{R}(I,C;\mathcal{K},f),
    \label{eq:problem_retrieval}\\
    h
    &=\mathcal{H}(I,C,\mathcal{E}_k;\Phi),
    \label{eq:problem_reasoning}\\
    \mathcal{P}
    &=\Pi\!\left(\Gamma_q(I,h),\Gamma_e(I,\mathcal{E}_k)\right),
    \label{eq:problem_planning}\\
    M_r
    &=\operatorname{restore}\!\left(\Psi(I_r,p_r);I_r,I\right),
    \quad r\in\mathcal{P},
    \label{eq:problem_segmentation}\\
    (M^*,R^*)
    &=\Omega\!\left(\{M_r\}_{r\in\mathcal{P}},\mathcal{P},h\right).
    \label{eq:problem_selection}
\end{align}
\end{subequations}
Here $M^*$ is the selected mask and $R^*$ is the complete decision record. Each downstream module reads only the component of $h$ it requires: $\Gamma_q$ uses the effective appearance operator, $\Gamma_e$ compares query features against retrieved defect regions, and $\Omega$ checks the route and validation fields.

\subsection{Heterogeneous Evidence Bank and Retrieval}

Each entry in the evidence bank takes the form
\begin{equation}
    e_i=(I_i,t_i,b_i,m_i,\rho_i), \qquad \mathcal{K}=\{e_i\}_{i=1}^{N},
    \label{eq:bank}
\end{equation}
where $I_i$ is an annotated rail image, $t_i$ is a concise defect description, $b_i$ is a bounding box, $m_i$ is an optional pixel mask, and $\rho_i$ records data provenance. When a pixel mask is available, $b_i$ is computed as its minimum bounding rectangle; box-only entries are stored directly with $m_i=\varnothing$. Evidence and query sets follow the published split and filename boundaries, and any match with cosine similarity above 0.9999 is filtered out to prevent exact raster self-matches.

The frozen encoder stores unit-normalized evidence embeddings $\mathbf{z}_i=f_v(I_i)/\lVert f_v(I_i)\rVert_2$, while each query combines its visual and instruction embeddings as
\begin{equation}
    \mathbf{q}=\frac{\eta f_v(I)+(1-\eta)f_t(C)}
    {\lVert\eta f_v(I)+(1-\eta)f_t(C)\rVert_2}.
    \label{eq:query_embedding}
\end{equation}
After excluding near-duplicates above 0.9999 cosine similarity, the top-$k$ retrieved candidates are re-ranked using
\begin{equation}
    d_i=(1-\mathbf{q}^{\mathsf T}\mathbf{z}_i)+
    \lambda\left(1-\frac{\min(A_I,A_i)}{\max(A_I,A_i)}\right),
    \label{eq:retrieval}
\end{equation}
where $A_I$ and $A_i$ denote image areas. The first term captures visual--semantic compatibility, and the second applies a mild penalty for resolution mismatch. Ordering the pool by ascending $d_i$ produces $\mathcal{E}_k=(e_{i_1},\ldots,e_{i_k})$, while the routing score remains the top content similarity $s^*=\mathbf{q}^{\mathsf T}\mathbf{z}_{i_1}$.

\subsection{Tiered Semantic State and Audit}
\label{sec:tier_reasoning}

\begin{figure*}[!t]
\centering
\includegraphics[width=0.71\textwidth]{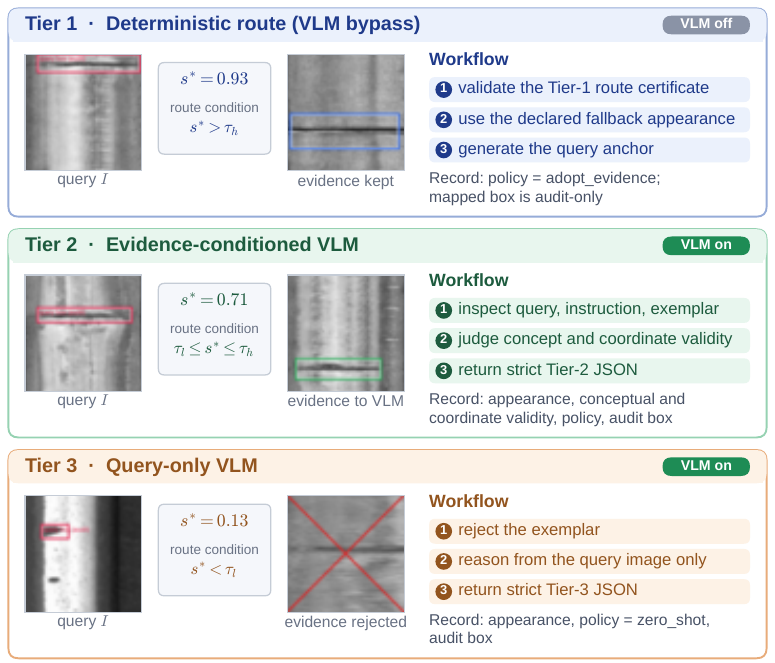}
\caption{Three-tier semantic routing and validation via label-free quantiles~\eqref{eq:tier}, assigning each query to Tier~1 (VLM bypass), Tier~2 (evidence-conditioned VLM), or Tier~3 (query-only VLM).}
\label{fig:tier_reasoning_overview}
\end{figure*}

To allocate multimodal reasoning according to retrieval confidence, a label-free prescan caches the batch similarity scores and derives two quantile cutoffs $\tau_h>\tau_l$. Each query is assigned to one of three tiers:
\begin{equation}
T(s^*)=
\begin{cases}
1, & s^*>\tau_h,\\
2, & \tau_l\leq s^*\leq\tau_h,\\
3, & s^*<\tau_l.
\end{cases}
\label{eq:tier}
\end{equation}
The upper and lower cutoffs each target 20\% of the unlabeled query batch, subject to a minimum separation of 0.005 so that the middle tier remains well defined. Fig.~\ref{fig:tier_reasoning_overview} summarizes the inputs, workflow, and logged outputs for each tier.

Tier~1 handles high-similarity queries deterministically without calling the VLM, provided that retrieval returns finite-similarity evidence, an \emph{adopt-evidence} policy is declared, and no reasoning fallback is triggered; because no VLM appearance label is produced, Tier~1 uses its declared fallback operator. Tier~2 prompts the VLM with both the query and retrieved exemplar to evaluate conceptual and coordinate plausibility, returning \emph{defect appearance}, \emph{conceptual validity}, \emph{coordinate validity}, \emph{policy}, and an inspection box. Tier~3 runs query-only structured reasoning when retrieval similarity is low, outputting defect appearance, policy, and an inspection box.

Although the VLM schema allows \emph{dark}, \emph{bright}, and \emph{crack}, our pipeline maps all three labels conservatively to the \emph{dark} saliency operator so that specular highlights on polished rail heads do not trigger bright-only proposals; Tier~1 uses its declared \emph{dark} or unsigned \emph{auto} fallback. Eligibility for evidence-conditioned masks follows the route checks in Section~\ref{sec:selector}, and \emph{conceptual validity} also gates anchor refinement on high-resolution square images. Full Tier~2/3 prompt templates, exact JSON field keys and schemas, and the Tier~1 route certificate are listed in Section~S-I of the Supplementary Material.

\subsubsection{Validation and Routing Rules}
\label{sec:tier_validation}
\begin{itemize}
  \item Every required field must be present with a valid categorical value; malformed or incomplete records fail closed.
  \item Tier~1 requires the deterministic bypass certificate with the \emph{adopt-evidence} policy. Tier~2 accepts \emph{adopt-evidence}, \emph{concept-guided search}, or \emph{zero-shot}, whereas Tier~3 accepts only \emph{zero-shot}. These policy labels verify record integrity, while spatial coordinates come solely from the query-space proposal maps.
  \item The predicted \emph{box} field is logged strictly for inspection and traceability; SAM2 prompts are generated from query saliency and evidence contrast in query coordinates.
  \item All recognized VLM appearance labels (\emph{dark}, \emph{bright}, \emph{crack}) normalize to \emph{dark} for saliency calculation, leaving only Tier~1 to use its declared fallback operator.
\end{itemize}

\subsection{Complementary Query-Space Proposal Generation}
\label{sec:proposal}

Spatial hypotheses originate from two complementary query-space sources. The first is a reflection-aware saliency operator that defines the whole-image anchor (candidate zero). Given the grayscale query $G$, row and column illumination trends are removed via
\begin{equation}
    G'=G-\operatorname{med}_{\mathrm{row}}(G)-
    \operatorname{med}_{\mathrm{col}}(G)+\operatorname{med}(G).
    \label{eq:destripe}
\end{equation}
From $G'$, the active operator computes either dark-deviation saliency (used for all recognized VLM outputs and \emph{dark} fallbacks) or unsigned deviation (used for \emph{auto} fallbacks). Pixels at or above the 99th percentile of positive saliency undergo morphological opening with a $3\times3$ kernel and connected-component grouping. Components smaller than four pixels are discarded, and those near the image edge receive a fixed penalty. The geometric centroid of the component carrying the largest penalized saliency mass defines the anchor point $p_0$, falling back deterministically to the global peak or support centre if no component survives.

The second source derives additional centres from local CLIP feature contrast against retrieved exemplars. Each retrieved defect crop yields a positive embedding $\mathbf{u}_i^+$, while adjacent background patches around its box yield background embeddings $\mathbf{u}_{ij}^-$. Partitioning the query into a fixed window grid with embeddings $\mathbf{w}_{\ell}$, we score each window by its positive similarity and background-subtracted contrast:
\begin{align}
    a_{\ell}^{+}&=\max_i\mathbf{w}_{\ell}^{\mathsf T}\mathbf{u}_i^+,\\
    a_{\ell}^{c}&=a_{\ell}^{+}-\max_{i,j}\mathbf{w}_{\ell}^{\mathsf T}\mathbf{u}_{ij}^-.
    \label{eq:evidence_contrast}
\end{align}
Overlapping window scores are averaged across pixels, normalized, and clipped at zero for negative contrast. Each map is thresholded at its 95th percentile to locate the saliency-weighted component centroid in query coordinates. Because subtracting adjacent background suppresses normal rail texture shared with an exemplar, the contrast centre takes priority over the positive-only centre. After removing duplicate locations, at most three centres are retained: the query anchor followed by up to two leading evidence centres. Brightness-perturbed maps are computed solely for proposal diagnostics.

\begin{figure*}[!t]
\centering
\includegraphics[width=0.71\textwidth]{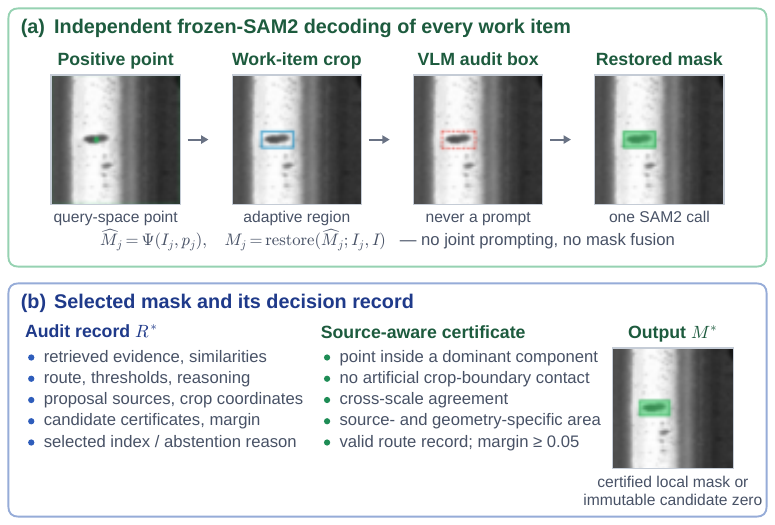}
\caption{Candidate decoding and selection. (a)~Independent frozen-SAM2 decoding and full-image restoration for a single work item. (b)~Source-aware certification and decision-record generation.}
\label{fig:selector_decode}
\end{figure*}

\subsection{Geometry-Adaptive Work Items and Independent SAM2 Decoding}

Each retained centre expands into geometry-adaptive crops matched to the frame's aspect ratio. Narrow rail strips (aspect ratio at least 4) use regions spanning the full short dimension with lengths of 160, 320, and 512 pixels along the rail axis; square and wide scenes use crops of 256, 512, and 768 pixels. Around the anchor centre, we add axial shifts of one-quarter crop width (two offsets for strips, four for non-strip images), whereas evidence centres use centred crops alone. Candidate zero always spans the full image, yielding at most 24 work items per query with exact point-coordinate mapping between local and global frames.

Frozen SAM2 decodes each crop $I_j$ and local positive point $p_j$ independently:
\begin{equation}
    \widehat M_j=\Psi(I_j,p_j), \qquad
    M_j=\operatorname{restore}(\widehat M_j;I_j,I).
    \label{eq:independent_decode}
\end{equation}
We take the highest-scoring mask returned for that point and paste it back into $H\times W$ image coordinates intact. Keeping every work item separate eliminates cross-prompt interference and mask-fusion artefacts, ensuring that any chosen mask traces directly to a single crop, point, and decoder pass.

\subsection{Source-Aware Conservative Selection and Audit}
\label{sec:selector}

Fig.~\ref{fig:selector_decode}(b) summarizes the selection rules. Candidate zero is the fallback baseline and stays unchanged unless a local group passes certification. Every local mask must first clear individual validity checks: at least four foreground pixels, containment of its positive point inside the mask, at least 0.80 of foreground area within that point's connected component, total coverage of at most 0.50 of the image, and zero contact with an artificial crop border.

Valid masks sharing the same centre rank are then evaluated for cross-scale agreement via intersection over union (IoU). For candidate $j$ decoded at scale $s_j$, consensus across other scales is measured by
\begin{equation}
    \chi_j=\operatorname{median}_{s\neq s_j}
    \left[\max_{\ell:\,s_\ell=s}\operatorname{IoU}(M_j,M_\ell)\right].
    \label{eq:consensus}
\end{equation}
To qualify, a group needs support from at least two scales with supporting IoU $\ge 0.25$ and median consensus $\chi_j\ge 0.60$. Let
\begin{equation}
    \alpha_j=\frac{|M_j|}{\max(1,|M_0|)}
    \label{eq:anchor_area_ratio}
\end{equation}
denote the representative mask's area relative to candidate zero. Beyond structural consensus, acceptance rules depend on proposal source and image geometry. Anchor-centred groups on rail strips must satisfy $0.50\leq\alpha_j\leq1.00$; on non-strip images, anchor refinement requires $\alpha_j\leq0.05$, a short image side of at least 1024 pixels, valid Tier~2 JSON, and positive conceptual validity (\emph{Yes}).

Evidence-conditioned groups face stricter eligibility: they must come from source-centre rank~2 via the evidence-contrast map, satisfy $\alpha_j\leq0.05$, rely on at least two retrieved items, and carry either a valid Tier~1 bypass certificate (\emph{adopt-evidence} policy) or valid Tier~2 JSON without fallback. Positive-only evidence maps, lower-ranked centres, and Tier~3 evidence groups are therefore logged solely for diagnostics. Under these route and integrity checks, the evidence gate admits either conceptual-validity label while logging both conceptual and coordinate judgements in the decision record.

Within each certified group, candidates are ranked by supported-scale count, consensus $\chi_j$, absence of artificial-boundary contact, offset magnitude, and item index; competing certified groups follow the same scale-support and consensus order. The top group replaces candidate zero only if its consensus exceeds the runner-up certified group by at least 0.05 (treating a lone certified group's competing consensus as zero); otherwise, the selector abstains and outputs candidate zero. By design, the selector inspects only masks, crop geometry, source tags, and validation fields, and its input validator rejects ground-truth masks, evaluation metrics, dataset names, or filenames.

For every query, the audit record saves the retrieved items, similarity scores, quantile cutoffs, route, VLM record, proposal centres, crop coordinates, prompts, certificate evaluations, selected index, abstention reason, final mask, and runtime metadata, enabling exact replay of every selection decision.

\begin{algorithm}[!t]
\scriptsize
\DontPrintSemicolon
\SetAlgoNlRelativeSize{0}
\LinesNumbered
\SetKwInput{KwIn}{Input}
\SetKwInput{KwOut}{Output}
\KwIn{query batch $\mathcal{Q}=\{(I_j,C_j)\}$; bank $\mathcal{K}$; frozen $f,\Phi,\Psi$; deterministic $\Gamma_q,\Gamma_e,\Pi,\Omega$}
\KwOut{$\{(M_j^*,R_j^*)\}$}
Encode every query and retrieve $\mathcal{E}_{k,j}$ with~\eqref{eq:retrieval}; cache $s_j^*$\;
Set $\tau_h$ and $\tau_l$ from the unlabeled score quantiles\;
\ForEach{$(I_j,C_j)\in\mathcal{Q}$}{
  assign route $T_j$ with~\eqref{eq:tier}; obtain or replay its fixed record\;
  validate Tier~1 \emph{adopt-evidence} or Tier~2/3 JSON; set effective operator\;
  compute 99th-percentile query anchor centre $p_{j,0}$\;
  compute evidence-positive and evidence-contrast query maps\;
  assemble $p_{j,0}$ and $\le 2$ leading evidence centres without coordinate transfer\;
  build geometry-adaptive multi-scale crops (candidate zero covers whole image)\;
  \ForEach{work item $r$}{
    independently decode $\widehat M_{j,r}=\Psi(I_{j,r},p_{j,r})$\;
    restore $\widehat M_{j,r}$ to $M_{j,r}$ in the coordinates of $I_j$\;
  }
  revalidate route, schema, and fallback status; compute certificates\;
  $r^*\leftarrow\Omega(\{M_{j,r}\})$ if one group passes with sufficient margin; else $0$\;
  set $M_j^*\leftarrow M_{j,r^*}$ and store complete audit record $R_j^*$\;
}
\caption{Evidence-aware training-free ERA-Rail inference.}
\label{alg:era_rail}
\end{algorithm}

\subsection{Algorithm Description}

Algorithm~\ref{alg:era_rail} brings together batch retrieval, tiered semantic routing, independent SAM2 decoding, and conservative selection. The algorithm opens with batch retrieval and label-free quantile calibration (lines~1--2), then processes each query by validating its semantic route and setting the saliency operator (lines~3--5). After generating query-space centres and geometry-adaptive crops (lines~6--9), frozen SAM2 decodes and restores every work item independently (lines~10--12), and the selector applies source-aware certification before writing the final mask and audit record (lines~13--15).

\section{Experimental Settings}
\label{sec:experiments}

We evaluate a single frozen \method{} configuration across the complete official test partitions around four research questions. RQ1 compares \method{} against existing training-free segmentation methods on diverse rail datasets. RQ2 dissects the pipeline through ablations covering direct VLM boxes, the whole-image anchor, certificate families, and supervised proposal networks. RQ3 breaks down which spatial sources pass selection and tests the shared interface on box-only collections. RQ4 examines runtime and supervision trade-offs. Throughout, pixel-mask and box-only evaluations are reported separately, while trained detector-to-SAM models provide supervised reference points.

\subsection{Datasets and Evidence Roles}

Our evaluation spans seven public rail-defect benchmarks representing varied imaging geometries and label formats. RSDDs Type-I captures heavy-haul rail strips with relatively large defects, whereas RSDDs Type-II captures finer damage on metro-rail strips.\footnote{RSDDs Type-I and Type-II: \url{https://doi.org/10.21227/qtv6-n081}; dataset introduced in~\cite{gan2017hierarchical}.} The Link collection provides colour imagery, aligned depth maps, and pixel defect masks.\footnote{Link: \url{https://github.com/neu-rail-rsdds/rsdds.git}.} Rail400-NC3 and Rail400-NC8 contain $2048\times2000$ surface images with varied framing and defect appearance.\footnote{Rail400-NC3 and Rail400-NC8: \url{https://github.com/sirlis/RailDefect}.} Finally, Roboflow-8uiev\footnote{Roboflow-8uiev: \url{https://universe.roboflow.com/ai-9hjda/railway-8uiev/dataset/1}.} and Roboflow-q0ipx\footnote{Roboflow-q0ipx: \url{https://universe.roboflow.com/yjd-pu1sw/railway-q0ipx/dataset/1}.} supply bounding-box labels only.

Table~S-VIII in Section~S-IV of the Supplementary Material lists the full split counts: the five pixel-annotated benchmarks comprise 222 test queries and 885 evidence entries, and the two box-only collections add 47 queries and 304 evidence entries (269 queries and 1189 evidence entries overall).

In line with a two-stage inspection workflow in which an upstream detector flags suspicious track frames prior to fine-grained delineation, all pixel-annotated test queries contain confirmed defect masks; the benchmark therefore evaluates pixel-level defect-extent segmentation on known-defect rail imagery rather than frame-level screening on defect-free passes. For aggregate reporting, our primary equal-dataset mean weights all five pixel-annotated configurations equally. Because Rail400-NC3 and Rail400-NC8 share the same 80 image rasters under two annotation schemes, we also report a source-balanced mean that averages NC3 and NC8 first so each of the four underlying image sources receives equal weight. Pixel-mask and box-only Roboflow scores are kept in separate tables.

Although published split filenames are disjoint, a byte-level check found two Type-I and eight Type-II training files whose pixel rasters match test images. We retain the official splits in the main comparison to remain directly compatible with released PDSAM checkpoints and prior benchmarks, and we run a separate deduplication check that removes all ten copies from the RSDDs evidence banks to measure their exact impact.

\begin{table*}[!t]
\centering
\caption{Frozen Pipeline Parameters and Selector Thresholds Applied Across All Benchmarks}
\label{tab:hyperparams}
\footnotesize
\renewcommand{\arraystretch}{1.02}
\setlength{\tabcolsep}{5pt}
\begin{tabularx}{\textwidth}{@{}l>{\raggedright\arraybackslash}X@{}}
\toprule
Pipeline stage & Frozen parameters and thresholds \\
\midrule
Retrieval \& routing & CLIP ViT-B/32; $k=6$; $\eta=0.95$; $\lambda=0.1$; near-duplicate filter $>0.9999$; tier targets $20\%/60\%/20\%$; minimum cutoff gap $\tau_h-\tau_l\ge 0.005$. \\
Query saliency (anchor) & Row/column destriping $G'$; 99th-percentile threshold; $3\times 3$ morphological opening; min component $4$~px; edge margin $0.5\%$ with $0.2$ penalty; all VLM labels $\to$ \emph{dark} (Tier~1 fallback: \emph{dark} on Type-I/II/q0ipx, \emph{auto} elsewhere). \\
Evidence contrast \& tiling & $\le 128$ windows at scales $\{0.12,0.24\}$, stride ratio $0.50$, 95th-percentile threshold; $\le 3$ centres, $\le 24$ work items; strip aspect $\ge 4.0$, strip lengths $\{160,320,512\}$~px; square sizes $\{256,512,768\}$~px; anchor shift $\pm 0.25$ crop width; SAM2.1 Hiera Base+. \\
Candidate validity & Foreground $\ge 4$~px; positive point inside mask; prompt component fraction $\ge 0.80$; image coverage $\le 0.50$; artificial crop-border contacts $=0$. \\
Cross-scale \& margin & Supported scales $\ge 2$; pairwise supporting IoU $\ge 0.25$; median consensus $\chi_j\ge 0.60$; winning group consensus margin $\ge 0.05$. \\
Source \& geometry gates & Strip anchor: $0.50\le\alpha_j\le 1.00$. Non-strip anchor: $\alpha_j\le 0.05$, short side $\ge 1024$~px, valid Tier~2 JSON, positive conceptual validity (\emph{Yes}). Evidence contrast: rank~2 only, $\alpha_j\le 0.05$, retrieved count $\ge 2$, valid Tier~1 bypass or Tier~2 JSON without fallback. \\
\bottomrule
\end{tabularx}
\end{table*}

\subsection{Implementation Details}

\method{} uses frozen CLIP ViT-B/32~\cite{clip} with $k=6$, $\eta=0.95$, and $\lambda=0.1$. Unlabeled query similarities partition each batch into three tiers targeting 20\%, 60\%, and 20\% of queries, with Tier~2 and Tier~3 enforcing strict JSON schemas.

The frozen evaluation archive stores 215 live VLM records across the seven benchmarks: 18 Link Tier~2/3 records generated with GPT-5.4 and 197 records across the remaining six datasets generated with Claude Opus~4.8 (reasoning effort \emph{xhigh}). During benchmark evaluation, the pipeline replays these validated JSON records deterministically. Because Link used a different VLM backend in the archived run, a controlled four-VLM regeneration check across all 41 official and confirmation Link queries verifies that VLM choice has zero effect on any Link mask or metric (Section~\ref{sec:results_link_vlm}).

Every recognized \emph{dark}, \emph{bright}, or \emph{crack} label maps to the dark-deviation saliency operator. For VLM-bypass Tier~1 queries, dataset metadata declare a fixed fallback operator: \emph{dark} for RSDDs Type-I, RSDDs Type-II, and Roboflow-q0ipx (reflecting a darker-than-rail prior), and unsigned \emph{auto} for the other datasets.

For evidence contrast, the proposal generator scans up to 128 query windows at relative scales of 0.12 and 0.24 (stride ratio 0.50) and extracts at most two centres per map; brightness scales of 0.90 and 1.10 are stored purely for diagnostics. Multi-scale planning uses at most three centres and 24 work items (strip lengths 160, 320, and 512 pixels; square sizes 256, 512, and 768 pixels; 0.25-width anchor offsets), decoded by frozen SAM2.1 Hiera Base+~\cite{ravi2024sam2}. The selector thresholds in Section~\ref{sec:selector} remain fixed across all datasets.

All rules, geometry bounds, appearance normalizations, and Tier~1 metadata defaults were configured on a designated development subset of the seven datasets and frozen prior to running the full 269-query evaluation; CLIP, the VLM, and SAM2 undergo no task-specific training, fine-tuning, prompt tuning, or score calibration. Deterministic replay validates Tier~2/3 raw JSON (syntax, fields, categories, and coordinate bounds) alongside Tier~1 bypass certificates, logging feature-index hashes, candidate plans, masks, decisions, and rejection reasons before test labels are opened. Table~\ref{tab:hyperparams} collects all frozen stage parameters and selector thresholds in one reference.

\subsection{Training-Free Comparators and Supervised Benchmarks}

Our main comparison covers methods that require no downstream parameter updates:
\emph{Structured VLM box + SAM2} feeds the VLM's predicted rectangle straight to frozen SAM2 to test direct semantic localization.
\emph{SAA+} combines GroundingDINO, SAM ViT-H, and four fixed rail-defect prompts under its published dataset-level min--max normalization and 0.5 threshold~\cite{cao2023saa}.
\emph{NACLIP} applies CLIP ViT-B/16 neighbour-aware attention and pixel-adaptive mask refinement (PAMR) with four normal-surface and four defect aliases, taking the published two-class argmax~\cite{hajimiri2025naclip}.
\emph{PerSAM} runs training-free SAM ViT-H~\cite{zhang2024persam} using a frozen-CLIP-selected development exemplar per query, with foreground-preserving max pooling for four supports whose reference features vanish under bilinear downsampling to the $64\times64$ SAM grid.
\emph{Matcher} pairs DINOv2 ViT-L with SAM ViT-H~\cite{liu2024matcher}, likewise selecting one development support image per query via frozen CLIP.

To gauge the headroom offered by rail-specific training, we include two supervised detector-to-SAM benchmarks: \emph{PDSAM + SAM ViT-L}~\cite{fang2025pdsam}, evaluated with its released dataset-specific detector checkpoints, and \emph{Learned-box SAM ViT-L}, which trains a YOLOv8n binary detector for 100 epochs on each development split (averaged across three fixed seeds). Three further controls isolate localization from mask decoding: \emph{ERA-Rail anchor} reports candidate zero before local selection, while \emph{PDSAM boxes + SAM2} and \emph{learned boxes + SAM2} pass supervised detector boxes into the exact same frozen SAM2 backend. Because released PDSAM checkpoints do not cover the Roboflow collections, PDSAM is evaluated on the five pixel-annotated datasets.

We also run five prompt-composition controls using the same routed query-saliency points and SAM2 backend: a single positive point, one positive point with four local negatives, three positive points decoded jointly, three independently decoded masks combined by union, and the highest-SAM-score candidate among three independent decodes.

To isolate selection behaviour without regenerating candidate masks, we replay the selector on the frozen 269-query archive under source restrictions (\emph{anchor-centred only} versus \emph{evidence-contrast only}) and single-family predicate ablations (dropping cross-scale, geometry, or reasoning checks one at a time). All selected indices are locked before opening ground truth; these replays measure how eligibility rules reshape final outputs over a fixed candidate pool, whereas causal attribution to proposal generation itself would require regenerating spatial hypotheses.

Finally, three post-freeze checks test holdout stability, duplicate evidence, and online routing without batch lookahead. The disjoint same-source holdout evaluates the frozen pipeline on 108 previously unseen queries from the same seven sources (50 pixel-mask and 58 box-proxy images) paired with 205 disjoint evidence images, testing internal membership generalization. The RSDDs deduplication check removes the two Type-I and eight Type-II duplicate training rasters, rebuilds CLIP indices and candidate masks on the pruned banks while keeping stored VLM fields fixed, and re-runs the exact Table~\ref{tab:pixel_results} selector on the 39 official queries.

The online-routing replay tests two zero-future-lookahead alternatives to batch-quantile prescanning on the frozen 269-query archive: offline evidence-bank leave-one-out (Bank-LOO) thresholds frozen purely from each dataset's CLIP bank features (excluding self and $>0.9999$ near-duplicates) before seeing any test frame, and a causal online stream that starts from Bank-LOO for the first five queries and updates $(\tau_h,\tau_l)$ using only past unlabeled queries (evaluated in filename order and across 200 random arrival orders). As in the predicate replays above, this archive check keeps decoded candidate masks and archived VLM records fixed and resolves queries without an archived Tier~2 record fail-closed.

\subsection{Evaluation Metrics and Reporting Policy}

For predicted mask $M$ and reference mask $Y$, we compute per-image
\begin{align}
\operatorname{Dice}&=\frac{2|M\cap Y|}{|M|+|Y|}, &
\operatorname{IoU}&=\frac{|M\cap Y|}{|M\cup Y|},\\
\operatorname{Precision}&=\frac{|M\cap Y|}{|M|}, &
\operatorname{Recall}&=\frac{|M\cap Y|}{|Y|},
\end{align}
and macro-average them within each dataset. To construct paired 95\% bootstrap confidence intervals, we resample queries with replacement inside each of the five pixel-annotated datasets, recompute paired mean differences per dataset, and average with equal weight (or resample shared Rail400 rasters jointly across NC3 and NC8 for source-balanced intervals), using 100{,}000 replicates with seed 33091.

On the two Roboflow benchmarks, filled bounding rectangles act as proxy references $Y_{\mathrm{box}}$. These scores measure coarse spatial coverage and naturally favour compact predictions in precision, whereas pixel-level boundary quality is assessed on the five pixel-annotated benchmarks.

Inference timings for \method{}, PDSAM, and learned-box SAM were recorded on an NVIDIA GeForce RTX 4080 SUPER (32~GB) running PyTorch 2.12.1 and CUDA 13.0. \method{} instruments retrieval, reasoning lookup, localization, SAM2 decoding, and total elapsed time; because the VLM stage reads cached responses and the selector executes separately, these figures represent an offline compute profile that excludes live VLM network latency and selector overhead. PDSAM logs per-image detector and SAM times, while learned-box runs log end-to-end evaluation duration. SAA+, NACLIP, PerSAM, and Matcher ran on an NVIDIA GeForce RTX 4090 D (24~GB) under identical software versions, so Table~\ref{tab:efficiency} reports hardware-specific runtimes for each implementation. Repeated runs of SAA+, NACLIP, and PerSAM with seed 0 and deterministic operators produced byte-identical hashes across all 269 masks. Training logs for newly fitted detectors separate data preparation, training, and inference costs.

\section{Experimental Results and Analysis}
\label{sec:results}

\begin{table*}[!t]
\centering
\caption{Primary Training-Free Segmentation Comparison on Five Pixel-Annotated Datasets (Per-Image Macro Metrics; Bold Marks the Best Value in Each Block)}
\label{tab:pixel_results}
\footnotesize
\renewcommand{\arraystretch}{0.88}
\setlength{\tabcolsep}{6pt}
\begin{tabular}{@{}llrrrr@{}}
\toprule
Dataset & Method & Dice $\uparrow$ & IoU $\uparrow$ & Precision $\uparrow$ & Recall $\uparrow$ \\
\midrule
\multirow{6}{*}{RSDDs Type-I}
 & Structured VLM box + SAM2 & 0.3070 & 0.2208 & 0.3367 & 0.3216 \\
 & SAA+ & 0.1874 & 0.1464 & 0.1531 & \textbf{0.9813} \\
 & NACLIP & 0.0085 & 0.0043 & 0.0044 & 0.1887 \\
 & PerSAM (CLIP-selected 1-shot) & 0.2604 & 0.2171 & 0.3582 & 0.7498 \\
 & Matcher (CLIP-selected 1-shot) & 0.5116 & 0.4100 & 0.4640 & 0.7354 \\
 & ERA-Rail & \textbf{0.6306} & \textbf{0.5256} & \textbf{0.6844} & 0.8008 \\
\midrule
\multirow{6}{*}{RSDDs Type-II}
 & Structured VLM box + SAM2 & 0.3734 & 0.2930 & 0.3492 & 0.4431 \\
 & SAA+ & 0.5555 & 0.4583 & 0.5588 & 0.5829 \\
 & NACLIP & 0.2129 & 0.1362 & 0.1703 & 0.6933 \\
 & PerSAM (CLIP-selected 1-shot) & 0.0830 & 0.0560 & 0.0664 & \textbf{0.9721} \\
 & Matcher (CLIP-selected 1-shot) & 0.5222 & 0.4232 & 0.4911 & 0.8067 \\
 & ERA-Rail & \textbf{0.7196} & \textbf{0.6019} & \textbf{0.7053} & 0.7855 \\
\midrule
\multirow{6}{*}{Link}
 & Structured VLM box + SAM2 & 0.1331 & 0.1003 & 0.2087 & 0.2042 \\
 & SAA+ & 0.6877 & 0.5970 & 0.7750 & 0.6623 \\
 & NACLIP & 0.0663 & 0.0359 & 0.1400 & 0.2032 \\
 & PerSAM (CLIP-selected 1-shot) & 0.4223 & 0.3457 & 0.6735 & 0.4511 \\
 & Matcher (CLIP-selected 1-shot) & \textbf{0.7236} & \textbf{0.6248} & \textbf{0.8180} & \textbf{0.7514} \\
 & ERA-Rail & 0.2882 & 0.2329 & 0.6989 & 0.2833 \\
\midrule
\multirow{6}{*}{Rail400-NC3}
 & Structured VLM box + SAM2 & 0.2533 & 0.1944 & 0.3233 & 0.2579 \\
 & SAA+ & 0.0335 & 0.0172 & 0.0173 & \textbf{0.9282} \\
 & NACLIP & 0.0558 & 0.0316 & 0.0484 & 0.3823 \\
 & PerSAM (CLIP-selected 1-shot) & 0.0888 & 0.0656 & 0.0801 & 0.9043 \\
 & Matcher (CLIP-selected 1-shot) & 0.2133 & 0.1725 & 0.2220 & 0.7382 \\
 & ERA-Rail & \textbf{0.2964} & \textbf{0.2291} & \textbf{0.4249} & 0.5563 \\
\midrule
\multirow{6}{*}{Rail400-NC8}
 & Structured VLM box + SAM2 & \textbf{0.3284} & \textbf{0.2403} & \textbf{0.5423} & 0.2799 \\
 & SAA+ & 0.0631 & 0.0334 & 0.0335 & \textbf{0.9264} \\
 & NACLIP & 0.0802 & 0.0458 & 0.0744 & 0.4125 \\
 & PerSAM (CLIP-selected 1-shot) & 0.1235 & 0.0825 & 0.1347 & 0.8799 \\
 & Matcher (CLIP-selected 1-shot) & 0.2752 & 0.2103 & 0.3337 & 0.7537 \\
 & ERA-Rail & 0.2953 & 0.2171 & 0.5394 & 0.4742 \\
\midrule
\multirow{6}{*}{Equal-dataset mean}
 & Structured VLM box + SAM2 & 0.2790 & 0.2098 & 0.3520 & 0.3014 \\
 & SAA+ & 0.3054 & 0.2505 & 0.3075 & \textbf{0.8162} \\
 & NACLIP & 0.0847 & 0.0508 & 0.0875 & 0.3760 \\
 & PerSAM (CLIP-selected 1-shot) & 0.1956 & 0.1534 & 0.2626 & 0.7915 \\
 & Matcher (CLIP-selected 1-shot) & \textbf{0.4492} & \textbf{0.3682} & 0.4658 & 0.7571 \\
 & ERA-Rail & 0.4460 & 0.3613 & \textbf{0.6106} & 0.5800 \\
\midrule
\multirow{6}{*}{Source-balanced mean}
 & Structured VLM box + SAM2 & 0.2761 & 0.2079 & 0.3318 & 0.3095 \\
 & SAA+ & 0.3697 & 0.3068 & 0.3781 & \textbf{0.7885} \\
 & NACLIP & 0.0889 & 0.0538 & 0.0940 & 0.3706 \\
 & PerSAM (CLIP-selected 1-shot) & 0.2180 & 0.1732 & 0.3014 & 0.7663 \\
 & Matcher (CLIP-selected 1-shot) & \textbf{0.5004} & \textbf{0.4124} & 0.5128 & 0.7599 \\
 & ERA-Rail & 0.4836 & 0.3959 & \textbf{0.6427} & 0.5962 \\
\bottomrule
\end{tabular}
\end{table*}

\subsection{RQ1: How Does ERA-Rail Compare With Training-Free Segmentation Methods?}

Across the five pixel-annotated datasets in Table~\ref{tab:pixel_results}, \method{} achieves substantially higher overlap than direct VLM boxes, NACLIP, PerSAM, and SAA+, and operates at much higher precision than Matcher with statistically comparable Dice. Relative to Matcher, the equal-dataset Dice difference is $-0.0032$ (95\% paired bootstrap confidence interval, CI, $[-0.0598,+0.0552]$), placing the two methods within sampling uncertainty on overlap, while \method{} gains $+0.1448$ in precision ($[+0.0849,+0.2063]$) at $-0.1771$ lower recall ($[-0.2379,-0.1129]$). Source-balanced aggregates show the same precision--recall trade-off.

This shift toward precision reflects how conservative selection modifies the whole-image anchor. Broad anomaly maps and dense support-matching baselines retain wide foreground coverage, favouring recall at the cost of false positives. By contrast, \method{} starts from an anchor with 0.6404 recall and 0.5459 precision (Table~\ref{tab:ablation}) and swaps in a local crop only when cross-scale consensus and structural checks agree, tightening masks and lifting precision.

Link is the single pixel-annotated dataset where \method{} lags behind the leading reference-conditioned baselines, scoring 0.2882 Dice against 0.7236 for Matcher and 0.6877 for SAA+ (Table~\ref{tab:pixel_results}) and accounting for most of the equal-dataset gap. Precision on Link reaches 0.6989, comparable to SAA+ (0.7750) and PerSAM (0.6735), whereas recall drops to 0.2833, indicating that predicted masks land on the defect but cover only a small portion of it. Table~\ref{tab:selection} confirms that this under-coverage originates in the anchor: Link records zero anchor-centred replacements, 21 abstentions out of 23 queries, and two harmful evidence-contrast swaps (Section~\ref{sec:discussion}). Because certified local masks cannot exceed anchor area ($\alpha_j\leq1$, Section~\ref{sec:selector}), the selector has no mechanism to expand an under-segmented anchor produced by a compact 99th-percentile saliency peak and single SAM2 point. Methods that pool wider regions excel here: Matcher merges up to nine densely sampled masks and SAA+ pairs language-grounded regions with SAM, both reaching recall above 0.66. Direct VLM boxes fare worse (0.1331 Dice), and the 18 held-out Link confirmation queries behave identically (anchor Dice 0.2745, final Dice 0.2684; Supplementary Table~S-III). Because supervised proposal learning recovers most of this gap (PDSAM reaches 0.6712 Dice in Table~\ref{tab:ablation}), initial localization is the primary bottleneck on Link.

Because the 18 archived Link records were the only ones generated by GPT-5.4, we tested whether VLM choice influenced Link performance\label{sec:results_link_vlm}. Keeping retrieval, thresholds, and Tier~1 records fixed, we regenerated all Tier~2/3 records across the 23 official and 18 confirmation Link queries using four models: Claude Opus~4.8 (\emph{xhigh}), Claude Fable~5.1 (\emph{xhigh}), GPT-5.4 (\emph{high}), and GPT-6-Astra (\emph{high}). Although raw VLM labels shifted noticeably (the archived run assigned \emph{zero-shot} to 11 of 13 Tier~2 queries versus at most one across the four regenerated runs), appearance normalization mapped every query to the exact same saliency operator, yielding pixel-identical anchors, identical candidate masks, and identical selector decisions on all 41 queries (Supplementary Table~S-III). Even when regenerated Tier~2 records flipped conceptual validity from \emph{No} to \emph{Yes}, the same two evidence-contrast masks were accepted, leaving Link Dice, precision, and recall unchanged to four decimal places.

Stratifying all 222 pixel-mask queries by normalized ground-truth area confirms that \method{}'s precision gain holds across defect scales (Supplementary Fig.~S-1 and Table~S-V). Against Matcher, precision increases by $+0.195$ (95\% CI $[+0.092,+0.304]$) on small defects, $+0.124$ ($[+0.011,+0.234]$) on medium defects, and $+0.113$ ($[+0.025,+0.201]$) on large defects. On small defects, Dice rises from 0.365 to 0.451 ($\Delta +0.086$, $[-0.013,+0.190]$); restricting to the 205 queries with non-zero anchor recall yields a positive interval of $\Delta +0.111$ ($[+0.011,+0.217]$), whereas including the 17 zero-recall anchors widens the interval across zero. Medium and large defects show Dice differences of $-0.013$ ($[-0.108,+0.086]$) and $-0.089$ ($[-0.175,+0.000]$).

Roughly half of the precision advantage over Matcher already appears at the single-decode anchor stage (Supplementary Fig.~S-2 and Table~S-VI). Matcher draws one support exemplar and merges up to nine densely sampled masks (using a $64\times64$ point grid, dense multi-mask output, and up to 64 sampling iterations) with SAM ViT-H, whereas \method{}'s anchor performs a single SAM2.1 Hiera Base+ pass. Even at this anchor stage, \method{} exceeds Matcher by $+0.080$ in precision ($[+0.024,+0.137]$) with $-0.117$ lower recall ($[-0.177,-0.053]$) and a statistically indistinguishable Dice difference of $-0.027$ ($[-0.081,+0.029]$). Adding multi-scale refinement and conservative selection improves \method{} over its own anchor by $+0.024$ Dice ($[+0.009,+0.042]$), $+0.026$ IoU ($[+0.012,+0.043]$), and $+0.065$ precision ($[+0.032,+0.096]$), while reducing recall by $-0.060$ ($[-0.083,-0.038]$). Enabling evidence-contrast candidates alone produces minor changes whose confidence intervals span zero ($+0.006$ Dice, $[-0.004,+0.022]$; $-0.005$ precision, $[-0.032,+0.020]$), reflecting the five accepted evidence selections in Table~\ref{tab:selection}.

\subsection{RQ2: What Do the Controlled Comparisons Reveal?}

\begin{table*}[!t]
\centering
\caption{Supervised Detector-to-SAM Benchmarks and Controlled Ablations (Bold Marks the Best Value Within Each Block)}
\label{tab:ablation}
\footnotesize
\renewcommand{\arraystretch}{0.88}
\setlength{\tabcolsep}{6pt}
\begin{tabular}{@{}llrrrr@{}}
\toprule
Dataset/role & Configuration & Dice $\uparrow$ & IoU $\uparrow$ & Precision $\uparrow$ & Recall $\uparrow$ \\
\midrule
\multicolumn{6}{@{}l}{\textit{Supervised detector-to-SAM benchmarks}} \\
\multirow{2}{*}{RSDDs Type-I}
 & PDSAM + SAM ViT-L & 0.7229 & 0.6390 & 0.6916 & 0.7784 \\
 & Learned-box SAM ViT-L & \textbf{0.8178} & \textbf{0.7070} & \textbf{0.7800} & \textbf{0.9008} \\
\addlinespace[1pt]
\multirow{2}{*}{RSDDs Type-II}
 & PDSAM + SAM ViT-L & 0.6712 & 0.5540 & 0.6053 & 0.7968 \\
 & Learned-box SAM ViT-L & \textbf{0.7345} & \textbf{0.6101} & \textbf{0.6563} & \textbf{0.8888} \\
\addlinespace[1pt]
\multirow{2}{*}{Link}
 & PDSAM + SAM ViT-L & \textbf{0.6712} & \textbf{0.5931} & \textbf{0.7414} & \textbf{0.6461} \\
 & Learned-box SAM ViT-L & 0.4788 & 0.3884 & 0.6606 & 0.4117 \\
\addlinespace[1pt]
\multirow{2}{*}{Rail400-NC3}
 & PDSAM + SAM ViT-L & \textbf{0.5271} & \textbf{0.4137} & \textbf{0.4793} & \textbf{0.7047} \\
 & Learned-box SAM ViT-L & 0.4993 & 0.3742 & 0.4329 & 0.6953 \\
\addlinespace[1pt]
\multirow{2}{*}{Rail400-NC8}
 & PDSAM + SAM ViT-L & \textbf{0.5668} & \textbf{0.4559} & \textbf{0.6157} & 0.5780 \\
 & Learned-box SAM ViT-L & 0.5603 & 0.4323 & 0.5660 & \textbf{0.6592} \\
\addlinespace[1pt]
\multirow{2}{*}{Equal-dataset mean}
 & PDSAM + SAM ViT-L & \textbf{0.6318} & \textbf{0.5311} & \textbf{0.6267} & 0.7008 \\
 & Learned-box SAM ViT-L & 0.6181 & 0.5024 & 0.6191 & \textbf{0.7111} \\
\midrule
\multicolumn{6}{@{}l}{\textit{Training-free system controls (equal-dataset means)}} \\
Direct coordinate & Structured VLM box + SAM2 & 0.2790 & 0.2098 & 0.3520 & 0.3014 \\
Candidate zero & ERA-Rail anchor & 0.4219 & 0.3348 & 0.5459 & \textbf{0.6404} \\
Source restriction & Anchor-centred only & 0.4401 & 0.3554 & \textbf{0.6167} & 0.5763 \\
Source restriction & Evidence-contrast only & 0.4282 & 0.3410 & 0.5413 & 0.6397 \\
Full method & ERA-Rail & \textbf{0.4460} & \textbf{0.3613} & 0.6106 & 0.5800 \\
\midrule
\multicolumn{6}{@{}l}{\textit{Supervised proposals with frozen SAM2 (equal-dataset means)}} \\
Same SAM2 & PDSAM boxes + SAM2 & \textbf{0.5910} & \textbf{0.4814} & 0.5391 & 0.7428 \\
Same SAM2 & Learned boxes + SAM2 & 0.5903 & 0.4689 & \textbf{0.5514} & \textbf{0.7520} \\
\midrule
Difference & ERA-Rail $-$ anchor & $+0.0241$ & $+0.0265$ & $+0.0646$ & $-0.0604$ \\
\bottomrule
\end{tabular}
\end{table*}

Table~\ref{tab:ablation} lists per-dataset supervised detector-to-SAM baselines in the upper panel alongside equal-dataset ablations and frozen-SAM2 controls in the lower panels, where source-restricted rows replay selection on unchanged candidate masks. Full tables for prompt-composition controls, predicate ablations, and post-freeze checks are given in Section~S-II of the Supplementary Material (Tables~S-I--S-III).

Comparing \method{} against direct VLM boxes under the shared frozen SAM2 decoder shows a clear gain in overlap (Table~\ref{tab:ablation}), reflecting the combined effect of query-space saliency, evidence contrast, geometry-adaptive cropping, and conservative selection. Across the prompt-composition controls in Supplementary Table~S-I, \method{} also attains the highest Dice and precision. Adding local negative points, choosing by SAM's internal score, decoding three points jointly, or taking the union of three masks can raise recall through broader coverage, but each substantially degrades precision and overall overlap. Evaluating candidates separately under cross-scale and structural checks avoids this collapse.

Relative to the whole-image anchor (candidate zero), certified selection improves Dice by $+0.0241$ ($[+0.0091,+0.0422]$) and precision by $+0.0646$ ($[+0.0318,+0.0962]$), with a $-0.0604$ change in recall ($[-0.0832,-0.0375]$). Source-balanced means move in the same direction, raising Dice from 0.4601 to 0.4836 and precision from 0.5889 to 0.6427.

Source-restricted replays show that anchor-centred multi-scale refinement drives most of this improvement. Starting from the 0.4219 anchor, allowing anchor-centred candidates alone reaches 0.4401 Dice, whereas allowing evidence-contrast candidates alone reaches 0.4282; combining both reaches 0.4460. Full selection outperforms evidence-only selection by $+0.0178$ ($[+0.0075,+0.0286]$), while its $+0.0059$ edge over anchor-centred selection falls within sampling uncertainty ($[-0.0040,+0.0211]$). The two sources do not add linearly because competing candidate groups must clear the same consensus margin.

Dropping individual certificate families exposes distinct failure trade-offs (Supplementary Table~S-II). Removing reasoning checks admits six extra swaps, pushing harmful replacements from 23 to 28 and lowering Dice. Dropping cross-scale checks raises accepted swaps to 80 and harmful changes to 35 while hurting both overlap and recall. Relaxing geometry bounds lifts mean Dice slightly through a handful of large gains, yet triggers 140 replacements, 83 harmful swaps, and lower recall. The full certificate keeps harmful replacements lowest among all variants, showing why image-level error counts matter alongside mean Dice.

Removing the ten byte-duplicate RSDDs training images changes only a single certified Type-II selection (Supplementary Table~S-III). Equal-dataset RSDDs Dice shifts from 0.6751 to 0.6598 ($\Delta -0.0153$, $[-0.0476,+0.0013]$): Type-I moves from 0.6306 to 0.6312 ($+0.0006$), while Type-II moves from 0.7196 to 0.6883 ($-0.0313$, $[-0.0954,+0.0015]$). Neither interval excludes zero, and the Type-II drop traces to one query whose evidence-contrast mask reverts to the whole-image anchor after pruning, showing a localized sensitivity to duplicate references.

On the disjoint same-source holdout (Supplementary Table~S-III), the selector improves over its anchor on the 11 Type-I and 19 Type-II queries, dips slightly on the 18 Link queries, and abstains on all 58 Roboflow queries. On the single held-out Rail400 raster, however, it accepts harmful local masks under both NC3 and NC8 annotations, pulling equal-configuration pixel Dice down by 0.0587 and source-balanced Dice down by 0.0304 (from 0.4508 to 0.4204). This case illustrates a clear failure mode when cross-scale consistency certifies a compact non-defect patch on a small-target scene.

Replacing batch-quantile prescanning with strictly online thresholds leaves selector performance virtually unchanged on the frozen archive (Supplementary Table~S-III). Under offline Bank-LOO thresholds calibrated with zero test frames, 198 of 269 queries keep the same tier and 266 of 269 keep the exact same selector decision (zero changes on the 75 \emph{dark}-fallback queries, where saliency operators are tier-invariant; total accepted swaps shift from 61 to 58 and harmful swaps drop from 23 to 21). Equal-dataset pixel Dice is 0.4454 ($\Delta -0.0006$ vs.\ batch prescan, 95\% CI $[-0.0056,+0.0032]$; still $+0.0235$, $[+0.0091,+0.0411]$ above the anchor), precision rises to 0.6160, and source-balanced Dice is 0.4838 ($\Delta +0.0003$, $[-0.0035,+0.0038]$). All three changed selections revert Tier~1 evidence-contrast swaps to candidate zero (two harmful swaps on Link and Rail400-NC8 and one beneficial swap on Rail400-NC8); 33 queries on \emph{auto}-fallback datasets move from Tier~1 to Tier~2, where live execution would issue a Tier~2 VLM call and switch the saliency operator from \emph{auto} to \emph{dark}. A causal online stream using past-only quantiles after a five-frame Bank-LOO cold start attains 0.4463 Dice in filename order ($\Delta +0.0003$, $[0.0000,+0.0008]$) and $0.4451\pm0.0023$ across 200 random arrival orders (changing 2.05 decisions on average, range 0--7), while box-only Roboflow scores remain identical (0.4284).

Finally, passing supervised PDSAM or YOLOv8n boxes into the same frozen SAM2 backend retains substantially higher overlap (Table~\ref{tab:ablation}), confirming that the remaining gap between training-free and supervised performance stems from learned proposal localization.

\subsection{RQ3: Which Spatial Sources Pass the Conservative Certificate?}

\begin{table}[!t]
\centering
\caption{Selector Decisions Across All 269 Queries}
\label{tab:selection}
\footnotesize
\setlength{\tabcolsep}{3.5pt}
\begin{tabular}{@{}lrrrr@{}}
\toprule
Dataset & Queries & Anchor-ctr. & Evid.-contr. & Abstain \\
\midrule
RSDDs Type-I & 13 & 10 & 0 & 3 \\
RSDDs Type-II & 26 & 19 & 1 & 6 \\
Link & 23 & 0 & 2 & 21 \\
Rail400-NC3 & 80 & 13 & 0 & 67 \\
Rail400-NC8 & 80 & 14 & 2 & 64 \\
Roboflow-8uiev & 11 & 0 & 0 & 11 \\
Roboflow-q0ipx & 36 & 0 & 0 & 36 \\
\midrule
Total & 269 & 56 & 5 & 208 \\
\bottomrule
\end{tabular}
\end{table}

Most accepted local masks come from anchor-centred refinement of the query saliency proposal: across all 269 queries, Table~\ref{tab:selection} logs 56 anchor-centred swaps, five evidence-contrast swaps originating from retrieval contrast, and 208 abstentions retaining candidate zero, with every accepted mask traceable to its source and satisfied checks.

\begin{figure*}[!t]
\centering
\includegraphics[width=0.73\textwidth]{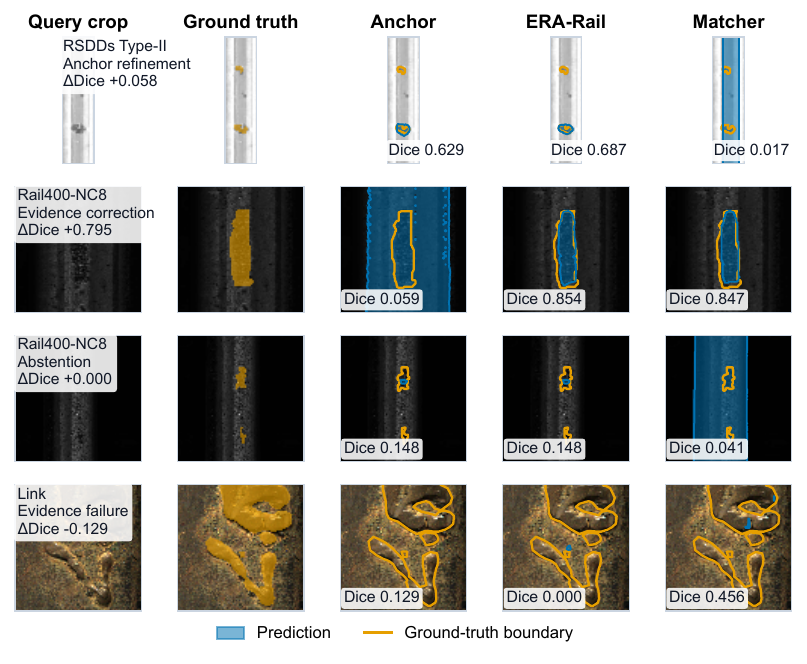}
\caption{Qualitative examples from the frozen evaluation run chosen by fixed rules (blue: prediction; orange: ground-truth boundary; Matcher uses CLIP-selected one-shot support). Displayed panels zoom on the target or false-positive region, while Dice is computed over the full image.}
\label{fig:qualitative_results}
\end{figure*}

Fig.~\ref{fig:qualitative_results} illustrates the four main selector behaviours using fixed, non-cherry-picked rules from top to bottom: the median beneficial anchor-centred replacement tightening an initially loose mask, the highest-Dice beneficial evidence-contrast replacement recovering a defect from an over-segmented anchor, the median-Dice pixel-mask abstention preserving candidate zero when no local candidate qualifies, and the median harmful evidence-contrast replacement on Link where a small, internally coherent mask locks onto the wrong repeated track structure (the first three rows crop around the defect support, whereas the failure row centres on the selected false-positive mask).

Plotting the per-query Dice change across all 61 replacements (Supplementary Fig.~S-3) shows a pronounced positive tail alongside a tight cluster near zero. Anchor-centred candidates drive the majority of both gains and minor losses, whereas the five evidence-contrast selections split into two large recoveries, two harmful swaps on Link, and one harmful swap on Rail400-NC8.

\begin{figure*}[!t]
\centering
\includegraphics[width=0.73\textwidth]{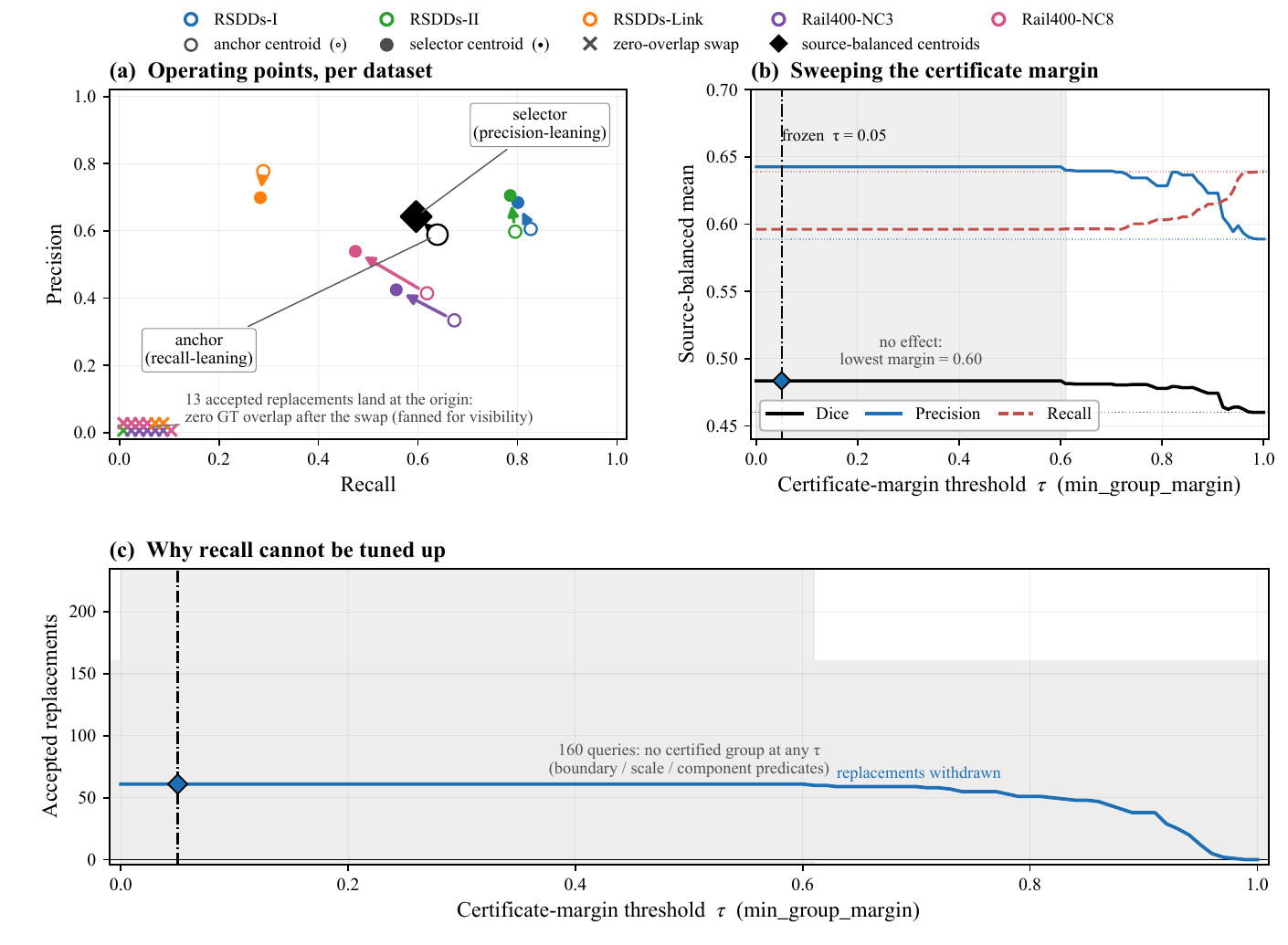}
\caption{Precision--recall trade-offs and certificate-margin sweep on $n = 222$ pixel-mask queries. (a)~Per-dataset anchor (hollow) versus selector (filled) centroids, source-balanced means (black), and zero-overlap swaps (crosses). (b)~Source-balanced metrics and (c)~accepted replacements versus margin threshold $\tau$ (dotted lines: anchor levels).}
\label{fig:operating_points}
\end{figure*}

Sweeping the consensus margin across the $n=222$ pixel-mask queries clarifies the two operating regimes (Fig.~\ref{fig:operating_points}; the 47 box-only queries are omitted because all abstain, and panels~(b,c) report source-balanced means). In Fig.~\ref{fig:operating_points}(a), local selection delivers strong precision gains with minimal recall loss on RSDDs Type-I and Type-II, steeper recall drops on Rail400-NC3 and NC8, and declines on both metrics for Link. Thirteen accepted replacements end up with zero ground-truth overlap (fanned as crosses near the origin, mostly swapping out anchors that already scored near zero); these non-empty mislocalized masks span 164--7{,}966 pixels and pass with margins of 0.82--0.96. Across all 61 accepted swaps, consensus margin correlates negatively with per-query Dice change (rank correlation $-0.20$), showing that margin captures geometric stability rather than calibrated mask accuracy.

Raising the margin threshold $\tau$ leaves predictions unchanged below $\approx0.60$, after which replacements withdraw monotonically and recall returns toward the anchor level (Fig.~\ref{fig:operating_points}(b,c)). Among the 161 abstained pixel-mask queries, 160 produce no certified candidate group at any threshold because boundary, scale, or component predicates fail. In practice, moving toward higher recall therefore means selecting candidate zero directly.

Full box-only results on Roboflow appear in Section~S-III of the Supplementary Material (Table~S-VII). \method{} handles both collections through the exact same evidence interface used for mask-derived boxes and achieves the highest mean proxy overlap and precision among the training-free baselines, with frozen SAM2 producing all final masks and the selector retaining candidate zero on every Roboflow query.

\subsection{RQ4: What Are the Computation and Supervision Trade-offs?}

\begin{table*}[!t]
\centering
\caption{Recorded Computation Times Across Training-Free and Supervised Methods ($\dagger$ Indicates RTX~4090~D Hardware)}
\label{tab:efficiency}
\footnotesize
\setlength{\tabcolsep}{6pt}
\begin{tabular}{@{}lccrrr@{}}
\toprule
Method & Task-specific training & Train time (s/run) & Timed (s/image) & Total (s/image) & FPS \\
\midrule
ERA-Rail & No & 0 & 9.2077 & 10.3927 & 0.0962 \\
SAA+$^\dagger$ & No & 0 & 0.7571 & 0.7973 & 1.2542 \\
NACLIP$^\dagger$ & No & 0 & 0.0178 & 0.0345 & 29.0054 \\
PerSAM$^\dagger$ & No & 0 & 0.2310 & 0.4002 & 2.4989 \\
Matcher$^\dagger$ & No & 0 & 3.1535 & 3.1905 & 0.3134 \\
PDSAM + SAM ViT-L & Yes & n.a. (released) & 0.3226 & 0.4418 & 2.2636 \\
Learned-box SAM ViT-L & Yes & 248.9 [119.7, 439.0] & -- & 0.4941 & 2.0240 \\
\bottomrule
\end{tabular}
\end{table*}

Training-free inference trades offline model training for heavier per-image hypothesis evaluation (Table~\ref{tab:efficiency}, measured under the protocol in Section~\ref{sec:experiments}). While evidence-bank construction and CLIP indexing happen once offline, runtime is dominated by building multi-scale crops and running independent SAM2 passes so that every spatial hypothesis remains traceable. Supervised pipelines shift this burden into training a dedicated detector, allowing fast single-box inference afterward. In Table~\ref{tab:efficiency}, \method{}, PDSAM, and learned-box inference ran on an RTX~4080 SUPER, whereas rows marked $\dagger$ and learned-detector training ran on an RTX~4090~D, so cross-hardware speeds are not directly comparable. Training time is reported per fitted detector run, timed inference sums instrumented stages while total time includes run overhead, and \method{}'s offline timing reads cached VLM responses without live network latency or separate selector execution.

\section{Discussion}
\label{sec:discussion}

Taken together, our experiments show that \method{} provides two complementary, reproducible operating points from frozen foundation models and reusable defect examples: the whole-image anchor offers higher recall, while conservative local selection shifts predictions toward higher precision without consulting ground-truth metrics (Fig.~\ref{fig:operating_points}). In practice, inspection teams would choose one fixed operating rule before deployment depending on whether screening recall or low false-alarm precision matters more.

The failures on Link point to two concrete boundaries of the current design. First, geometric consistency does not guarantee semantic identity. Both accepted evidence-contrast swaps on Link were harmful (one via Tier~1, the other via valid Tier~2 JSON with negative conceptual validity, \emph{No}), because the current evidence gate checks route integrity without rejecting negative conceptual judgements; repeated rail-fastener and track textures can therefore yield compact, cross-scale-consistent masks on the wrong structure. Second, the selector cannot fix an under-segmented anchor. On Link, recall stays at 0.2833 alongside 0.6989 precision, zero anchor-centred crops pass certification, and every certified candidate is constrained to be no larger than the anchor ($\alpha_j\leq1$). Common workarounds fail to solve this cleanly: joint multi-point prompting and mask union recover recall only by severely sacrificing precision across all datasets (Supplementary Table~S-I), while lowering the anchor saliency cutoff across the 99.5th, 98th, 97th, 95th, and 90th percentiles on the 18 Link confirmation queries never raises anchor recall and drops it significantly at the 98th percentile as the dominant component drifts onto specular reflections and rail edges (Supplementary Table~S-IV). Addressing extended defects on Link will require introducing recall-oriented candidates, such as certified regions larger than the anchor or independently decoded secondary saliency peaks, frozen within the rule set prior to evaluation.

High-resolution scenes in Rail400-NC3 and NC8 present a complementary challenge: tiny defect footprints and varied backgrounds make saliency-to-crop localization fragile, consistent with the slightly higher overlap of direct VLM boxes on NC8 and the single-image holdout failure in Supplementary Table~S-III. Across all 61 accepted replacements in the official evaluation, 37 improved over the anchor, 23 degraded it, and one was neutral (with two of five evidence-contrast swaps beneficial). Strengthening evidence-to-query identity verification and small-defect localization therefore represents the highest-leverage next step for training-free rail inspection.

Three operational conditions also govern field deployment. First, although the primary benchmark calibrates three-tier quantiles across an unlabeled batch prescan, our online-routing replay confirms that freezing thresholds offline from the evidence bank or updating them causally from past unlabeled frames preserves 266 of 269 selector decisions and keeps equal-dataset Dice within 0.001 of batch prescanning (Supplementary Table~S-III); live deployment on \emph{auto}-fallback streams still calls for end-to-end validation whenever Tier~1 queries shift to Tier~2. Second, because the public benchmarks consist of confirmed-defect frames, continuous track-inspection deployment pairs \method{} with an upstream frame-level defect screener so that defect-free passes are filtered before pixel delineation. Third, our evaluation uses stored benchmark images and internal same-source holdouts; prospective validation on an operating railway line will be needed to test robustness under line speed, vibration, weather changes, sensor drift, alarm workflows, and real maintenance outcomes.

\section{Conclusion}
\label{sec:conclusion}

We presented \method{}, a training-free rail-surface defect segmentation framework combining frozen CLIP retrieval, three-tier multimodal reasoning, independent multi-scale SAM2 decoding, and source-aware conservative selection. On five official pixel-annotated rail benchmarks, \method{} improves both overlap and precision over its whole-image anchor, outperforms NACLIP, PerSAM, and SAA+, and achieves higher precision than Matcher at comparable Dice overlap. Controlled replays show that anchor-centred multi-scale refinement drives most of the accuracy gain, while evidence contrast offers auxiliary recoveries and reasoning and cross-scale predicates curb harmful replacements. Both the accepted refinements and the documented failure modes in Link, Rail400, and deduplication checks trace back to the same per-query decision archive, providing a transparent foundation for future training-free railway inspection systems.

\section*{Data and Code Availability}

All seven rail-surface defect datasets used in this study are publicly available from their original providers linked in Section~\ref{sec:experiments} and remain subject to their respective source licenses. The frozen inference pipeline, conservative selector, paired-bootstrap, predicate-replay, and online-routing replay scripts, together with audit manifests and per-query evaluation records, are openly available at \url{https://github.com/FreddyDylan/ERA-Rail}. The interactive HTML demonstration console is hosted online at \url{https://freddydylan.github.io/ERA-Rail/}.

\bibliographystyle{IEEEtran}
\bibliography{references}


\clearpage
\onecolumn
\setcounter{section}{0}
\setcounter{subsection}{0}
\setcounter{table}{0}
\setcounter{figure}{0}
\setcounter{equation}{0}
\renewcommand{\thesection}{S-\Roman{section}}
\renewcommand{\thesubsection}{\thesection-\Alph{subsection}}
\renewcommand{\thetable}{S-\Roman{table}}
\renewcommand{\thefigure}{S-\arabic{figure}}
\renewcommand{\theequation}{S-\arabic{equation}}

\begin{center}
{\LARGE\bfseries Supplementary Material\par}
\vspace{0.5em}
{\large ERA-Rail: Training-Free Rail-Surface Defect Segmentation with Independent Region Decoding and Conservative Selection\par}
\end{center}
\vspace{1.0em}

\noindent This supplementary document accompanies the main manuscript and provides: (i)~the exact Tier~1 route certificate, Tier~2/3 prompt templates, and JSON output schemas (Section~\ref{sec:s_prompts}); (ii)~controlled prompt-composition, predicate-family, post-freeze robustness, Link anchor-percentile, defect-size, operating-point, and per-query replacement diagnostic tables and figures (Section~\ref{sec:s_diagnostics}, Tables~\ref{tab:s_prompt_controls}--\ref{tab:s_budget_fairness} and Figs.~\ref{fig:s_defect_size}--\ref{fig:s_selector_delta}); (iii)~the box-only Roboflow proxy evaluation (Section~\ref{sec:s_boxonly}, Table~\ref{tab:s_roboflow}); (iv)~the complete official-split benchmark specification (Section~\ref{sec:s_benchmark}, Table~\ref{tab:s_data}); and (v)~links to the public repository and interactive demonstration console (Section~\ref{sec:s_code}).

\section{Tier Prompt Templates and Output Schemas}
\label{sec:s_prompts}

This section provides the exact Tier~2 and Tier~3 prompt templates, their required JSON output schemas, and the deterministic Tier~1 route certificate. Field semantics, route validation, and the fail-closed record rules are detailed in Section~III-C of the main text.

\subsection{Tier~1 Route Certificate: Deterministic Route (VLM Bypass)}
\label{sec:s_tier1}

No vision--language model (VLM) prompt is issued at Tier~1. A query is routed to Tier~1 only when all of the following hold: the routing score satisfies $s^*>\tau_h$ (high-confidence evidence), at least one evidence item is retrieved, the deterministic policy \texttt{adopt\_evidence} is declared, and no structured reasoning fallback is requested. The route certificate records:
\begin{lstlisting}[language={}]
{
  "tier": 1,
  "policy": "adopt_evidence",
  "evidence_eligible": true,
  "mapped_box": "audit-only, never a SAM2 prompt",
  "appearance_fallback": "declared operator (dark / auto)"
}
\end{lstlisting}

\subsection{Tier~2 Prompt Template: Evidence-Conditioned VLM}
\label{sec:s_tier2}

The model is instructed to (i)~classify the defect appearance, (ii)~judge whether the retrieved exemplar provides useful conceptual guidance, (iii)~judge whether the exemplar's coordinates are transferable to the query, and (iv)~choose a policy accordingly; the policy \texttt{concept\_guided\_search} applies to a valid concept paired with an invalid coordinate judgement. The prompt template is:
\begin{lstlisting}[language={}]
Role: You are a senior rail-surface defect inspection expert with
multi-level cautious reasoning capability.
Task: Localize the target defect in the "input image" (a rail-surface
image) and return your reasoning process and final result as a single
complete JSON object.

Defect visual features (important): Rail-surface defects typically
appear as dark patches, spalling, cracks, scratches, or pits on a
relatively bright rail surface, and are often small in area. Focus on
such local anomalies and ignore the normal light-dark striping and
reflections at the rail edge.

Known information:
- Text instruction (target defect description): "{text_prompt}"
- Input image: the rail-surface image to be inspected
- Reference exemplar image: a rail image known to contain the same
  defect class, with its defect bounding box given as {ref_box}
  (format [x, y, w, h], in exemplar-image pixel coordinates)

Strictly follow this Chain-of-Thought:
Step 0 [morphology]: Which visual class does this defect belong to?
This judgment drives the operator selection for pixel-level
localization.
  -> Determine defect_appearance in {"dark","bright","crack"}.
Step 1 [conceptual validity]: Can the defect in the reference exemplar
provide useful "morphology/texture" guidance for locating the target
in the input image?
  -> Determine conceptual_validity in {"Yes","No"}.
Step 2 [coordinate validity]: If the exemplar box were drawn at the
same coordinates in the input image, would it enclose the defect we
are looking for?
  -> Determine coordinate_validity in {"Yes","No"}.
Step 3 [execution policy]:
  * Both concept and coordinate valid (Yes,Yes): adopt the exemplar
    box directly as final_box (Policy 1).
  * Concept valid but coordinate invalid (Yes,No): take the exemplar
    defect as "inspiration" and re-localize the most similar defect
    globally in the input image (Policy 2).
  * Concept invalid (No,..): ignore the exemplar entirely and
    localize the defect in the input image independently (Policy 3).

Requirement: The final box must tightly bound the defect region (as
small as possible, just enclosing the defect); do not include large
patches of normal rail surface.

{output_format}
\end{lstlisting}

\noindent The required output schema is:
\begin{lstlisting}[language={}]
{
  "defect_appearance": "dark" | "bright" | "crack",
  "conceptual_validity": "Yes" | "No",
  "coordinate_validity": "Yes" | "No",
  "policy": "adopt_evidence" | "concept_guided_search"
            | "zero_shot",
  "box": [x, y, w, h]
}
\end{lstlisting}

\noindent Here \texttt{box} is in the query-image pixel coordinate system and is recorded for audit only. An example record is:
\begin{lstlisting}[language={}]
{
  "defect_appearance": "dark",
  "conceptual_validity": "Yes",
  "coordinate_validity": "No",
  "policy": "concept_guided_search",
  "box": [x, y, w, h]
}
\end{lstlisting}

\subsection{Tier~3 Prompt Template: Query-Only VLM}
\label{sec:s_tier3}

The model receives only the query image and the text instruction. It classifies the defect appearance, returns a tight query-image box, and emits the fixed policy \texttt{zero\_shot}; no evidence image is shown. The prompt template is:
\begin{lstlisting}[language={}]
Role: You are a rail-surface defect inspection expert.
Task: In the "input image" (a rail-surface image), localize the
defect strictly according to the text instruction.

Defect visual features (important): Defects typically appear as dark
patches, spalling, cracks, scratches, or pits on a relatively bright
rail surface, and are often small in area. Focus on local anomalies
and ignore the normal light-dark striping and reflections at the rail
edge.

Known information:
- Text instruction (target defect description): "{text_prompt}"
- Input image: the rail-surface image to be inspected

First judge the defect morphology, defect_appearance in
{"dark","bright","crack"} (used for the operator selection in
pixel-level localization); then ignore any reference information and
locate the target defect only in the input image. The final box must
tightly bound the defect region (as small as possible, just enclosing
the defect).

{output_format}
\end{lstlisting}

\noindent The required output schema is:
\begin{lstlisting}[language={}]
{
  "defect_appearance": "dark" | "bright" | "crack",
  "policy": "zero_shot",
  "box": [x, y, w, h]
}
\end{lstlisting}

\section{Controlled Diagnostics and Robustness Audits}
\label{sec:s_diagnostics}

\begin{figure}[!htbp]
\centering
\includegraphics[width=0.78\textwidth]{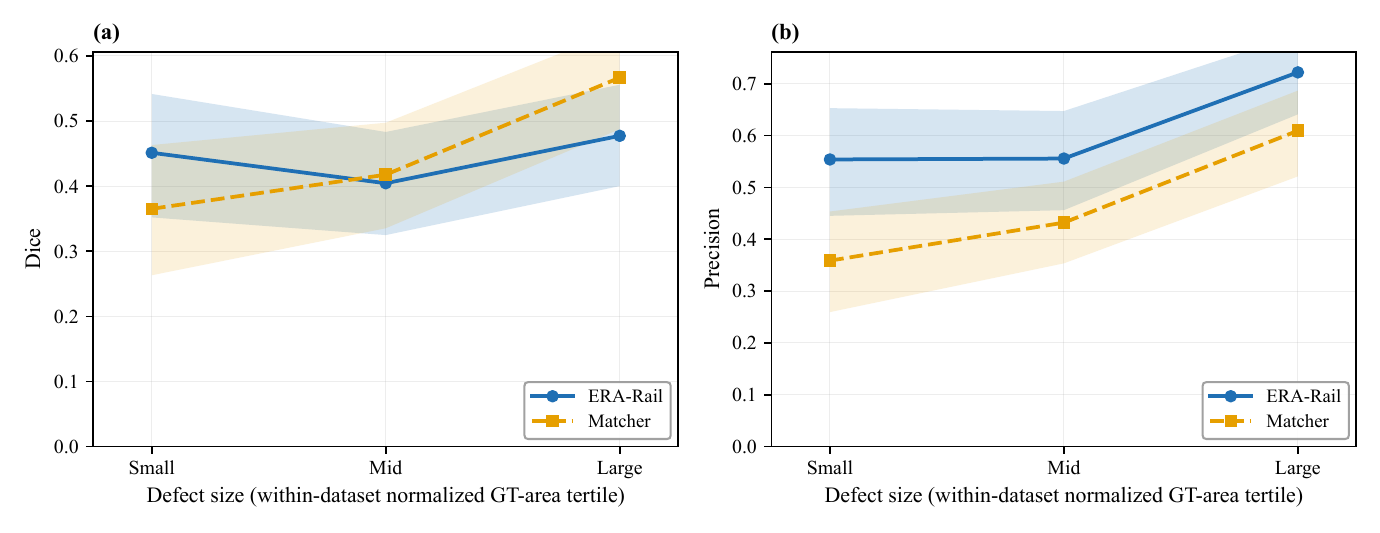}
\caption{Defect-size stratification of ERA-Rail versus Matcher across small, medium, and large ground-truth area tertiles ($n=222$, corresponding to Table~\ref{tab:s_defect_size_stratification}). (a)~Dice and (b)~Precision with shaded 95\% paired bootstrap CIs (100{,}000 replicates).}
\label{fig:s_defect_size}
\end{figure}

\begin{figure}[!htbp]
\centering
\includegraphics[width=0.80\textwidth]{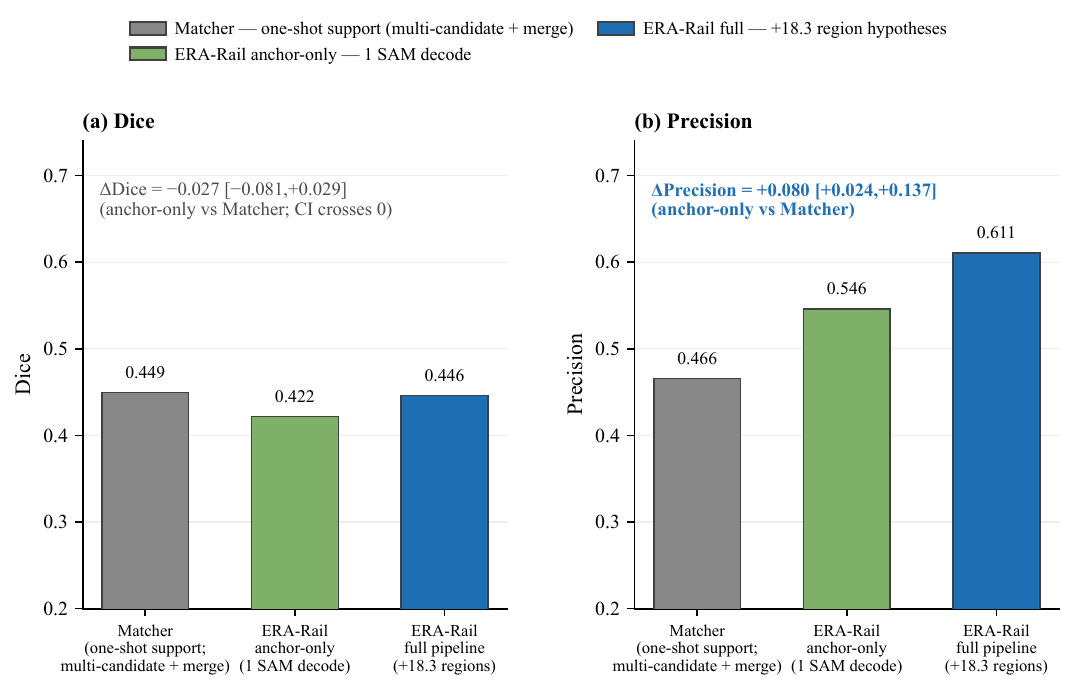}
\caption{Operating-point comparison of ERA-Rail and Matcher on $n=222$ pixel-mask queries (corresponding to Table~\ref{tab:s_budget_fairness}). (a)~Equal-dataset Dice and (b)~Precision with 95\% paired bootstrap CIs relative to Matcher.}
\label{fig:s_budget_fairness}
\end{figure}

\begin{figure}[!htbp]
\centering
\includegraphics[width=0.68\textwidth]{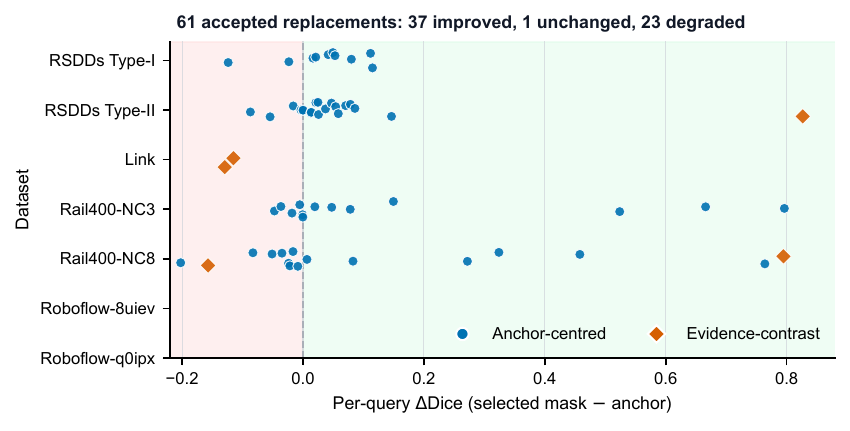}
\caption{Per-query Dice change across all 61 accepted replacements (Section~V-C of the main text). Blue circles denote anchor-centred refinements and orange diamonds denote evidence-contrast replacements; empty Roboflow rows reflect complete abstention.}
\label{fig:s_selector_delta}
\end{figure}

Table~\ref{tab:s_prompt_controls} reports prompt-composition diagnostics with frozen SAM2, Table~\ref{tab:s_predicate_replay} reports predicate-family sensitivity on the fixed candidate archive, and Table~\ref{tab:s_postfreeze_audits} reports post-freeze robustness checks covering disjoint confirmation, RSDDs deduplication, Link VLM regeneration, and online frozen-threshold routing. Table~\ref{tab:s_link_percentile_sweep} details the anchor saliency-percentile sweep on the 18 Link confirmation queries, while Tables~\ref{tab:s_defect_size_stratification}--\ref{tab:s_budget_fairness} and Figs.~\ref{fig:s_defect_size}--\ref{fig:s_selector_delta} provide the defect-size stratification, Matcher operating-point diagnostics, and per-query replacement distribution discussed in Sections~V-A and~V-C of the main text.

\begin{table}[!htbp]
\centering
\caption{Prompt-Composition Diagnostics With the Same Frozen SAM2 Backend. Values Are Equal-Dataset Means Over the Five Pixel-Annotated Configurations. The First Five Rows Reuse Routed Query-Saliency Points and Omit the Complete Multi-Region Certificate; the Last Row Is the Proposed Method. Bold Denotes the Best Value in Each Column.}
\label{tab:s_prompt_controls}
\footnotesize
\setlength{\tabcolsep}{6pt}
\begin{tabular}{@{}lrrrr@{}}
\toprule
Prompt and decision strategy & Dice $\uparrow$ & IoU $\uparrow$ & Precision $\uparrow$ & Recall $\uparrow$ \\
\midrule
Single routed positive point & 0.4219 & 0.3348 & 0.5459 & 0.6404 \\
Positive point with four local negatives & 0.3836 & 0.2975 & 0.4755 & 0.6798 \\
Three positive points; best SAM score & 0.3787 & 0.2984 & 0.4787 & 0.6534 \\
Three positive points decoded jointly & 0.3283 & 0.2545 & 0.3301 & 0.7969 \\
Union of three independently decoded masks & 0.2992 & 0.2284 & 0.3180 & \textbf{0.8106} \\
ERA-Rail independent candidates + certificate & \textbf{0.4460} & \textbf{0.3613} & \textbf{0.6106} & 0.5800 \\
\bottomrule
\end{tabular}
\end{table}

\begin{table}[!htbp]
\centering
\caption{Predicate-Family Sensitivity on the Fixed 269-Query Candidate Archive. Each Restricted Replay Removes One Certificate Family Without Regenerating Proposals or Masks. Accepted Counts All Local Replacements; Harmful Counts Replacements Whose Post-Hoc Dice Is Below Candidate Zero. Bold Denotes the Best Metric Value; Fewer Harmful Replacements Is Preferred.}
\label{tab:s_predicate_replay}
\footnotesize
\setlength{\tabcolsep}{5pt}
\begin{tabular}{@{}lrrrrrr@{}}
\toprule
Certificate & Dice $\uparrow$ & IoU $\uparrow$ & Precision $\uparrow$ & Recall $\uparrow$ & Accepted & Harmful $\downarrow$ \\
\midrule
Complete & 0.4460 & 0.3613 & 0.6106 & \textbf{0.5800} & 61 & \textbf{23} \\
Without cross-scale predicates & 0.4455 & 0.3606 & 0.6289 & 0.5566 & 80 & 35 \\
Without geometry predicates & \textbf{0.4510} & \textbf{0.3662} & \textbf{0.6348} & 0.5497 & 140 & 83 \\
Without reasoning predicates & 0.4436 & 0.3595 & 0.6198 & 0.5683 & 67 & 28 \\
\bottomrule
\end{tabular}
\end{table}

\begin{table}[!htbp]
\centering
\caption{Post-Freeze Robustness Checks. In the Confirmation Block, Reference Is the Whole-Image Anchor and Audited Is the Frozen Selector on Disjoint Same-Source Queries. In the RSDDs Block, Reference Matches the Official Full-Bank ERA-Rail Result in Table~II of the Main Text, While Audited Regenerates Candidates After Removing Every Train--Test Duplicate and Rebinding Retrieval to the Pruned Bank Under the Same Schema. Rail400 Confirmation Uses One Shared Image Under Two Annotation Schemes, and the Roboflow Row Uses Rectangle Proxies; All Other Rows Use Pixel Masks. In the Link VLM Block, Reference Is the Archived GPT-5.4 Record Set and Audited Replays the Frozen Pipeline With Tier~2/3 Records Regenerated by Each Listed VLM; Both Claude Runs Were Re-Decoded on GPU and Matched the Reference Masks Pixel for Pixel, and Both GPT Runs Reproduced Every Reference Selector Decision. In the Online-Routing Block, Reference Is Batch-Prescan ERA-Rail and Audited Replays Frozen Bank-LOO or Causal Past-Only Thresholds Over the Fixed 269-Query Candidate Archive.}
\label{tab:s_postfreeze_audits}
\footnotesize
\setlength{\tabcolsep}{5pt}
\begin{tabular}{@{}llrrrr@{}}
\toprule
Audit & Dataset or aggregate & Queries & Reference Dice & Audited Dice & $\Delta$ Dice \\
\midrule
\multicolumn{6}{@{}l}{\textit{Disjoint same-source confirmation}} \\
 & RSDDs Type-I & 11 & 0.6767 & 0.7029 & $+0.0261$ \\
 & RSDDs Type-II & 19 & 0.6717 & 0.7018 & $+0.0301$ \\
 & Link & 18 & 0.2745 & 0.2684 & $-0.0061$ \\
 & Rail400-NC3 & 1 & 0.0898 & 0.0131 & $-0.0767$ \\
 & Rail400-NC8 & 1 & 0.2709 & 0.0040 & $-0.2669$ \\
 & Pixel equal-configuration mean & 50 & 0.3967 & 0.3380 & $-0.0587$ \\
 & Pixel source-balanced mean & 50 & 0.4508 & 0.4204 & $-0.0304$ \\
 & Roboflow proxy mean & 58 & 0.4646 & 0.4646 & $0.0000$ \\
\midrule
\multicolumn{6}{@{}l}{\textit{RSDDs duplicate-evidence removal}} \\
 & RSDDs Type-I & 13 & 0.6306 & 0.6312 & $+0.0006$ \\
 & RSDDs Type-II & 26 & 0.7196 & 0.6883 & $-0.0313$ \\
 & Equal-dataset mean & 39 & 0.6751 & 0.6598 & $-0.0153$ \\
\midrule
\multicolumn{6}{@{}l}{\textit{Link VLM confound (official test 23 + confirmation 18 queries)}} \\
 & Claude Opus~4.8, \emph{xhigh} & 41 & 0.2882 / 0.2684 & 0.2882 / 0.2684 & $0.0000$ \\
 & Claude Fable~5.1, \emph{xhigh} & 41 & 0.2882 / 0.2684 & 0.2882 / 0.2684 & $0.0000$ \\
 & GPT-5.4, \emph{high} & 41 & 0.2882 / 0.2684 & 0.2882 / 0.2684 & $0.0000$ \\
 & GPT-6-Astra, \emph{high} & 41 & 0.2882 / 0.2684 & 0.2882 / 0.2684 & $0.0000$ \\
\midrule
\multicolumn{6}{@{}l}{\textit{Online frozen-threshold routing (fixed-candidate replay, 269 queries)}} \\
 & Bank-LOO (equal-dataset) & 222 & 0.4460 & 0.4454 & $-0.0006$ \\
 & Bank-LOO (source-balanced) & 222 & 0.4836 & 0.4838 & $+0.0003$ \\
 & Causal online (filename) & 222 & 0.4460 & 0.4463 & $+0.0003$ \\
 & Causal online (200 orders) & 222 & 0.4460 & 0.4451 & $-0.0009$ \\
\bottomrule
\end{tabular}
\end{table}

\begin{table}[!htbp]
\centering
\caption{Anchor Saliency-Percentile Sweep on the 18 Link Confirmation Queries (Anchor Dice, Precision, and Recall). Only the Anchor Threshold Percentile Changes; Frozen Reasoning Records, Candidate Generation, and the Conservative Selector Are Unchanged. $\Delta$ Columns Are Paired Differences Against the 99th-Percentile Setting With 100{,}000-Repetition Paired Percentile-Bootstrap 95\% Intervals (Seed 33091).}
\label{tab:s_link_percentile_sweep}
\footnotesize
\setlength{\tabcolsep}{5pt}
\begin{tabular}{@{}lrrrcc@{}}
\toprule
Percentile & Dice & Prec. & Recall & $\Delta$ Dice [95\% CI] & $\Delta$ Recall [95\% CI] \\
\midrule
99 (frozen) & 0.2746 & 0.4202 & 0.3973 & --- & --- \\
99.5 & 0.2726 & 0.4717 & 0.3714 & $-0.002$ $[-0.011,+0.005]$ & $-0.026$ $[-0.084,+0.014]$ \\
98 & 0.1819 & 0.3829 & 0.2548 & $-0.093$ $[-0.226,+0.014]$ & $-0.142$ $[-0.285,-0.020]$ \\
97 & 0.1955 & 0.4012 & 0.2889 & $-0.079$ $[-0.216,+0.031]$ & $-0.108$ $[-0.255,+0.016]$ \\
95 & 0.1953 & 0.4079 & 0.2840 & $-0.079$ $[-0.216,+0.031]$ & $-0.113$ $[-0.258,+0.009]$ \\
90 & 0.2412 & 0.4638 & 0.2981 & $-0.033$ $[-0.126,+0.043]$ & $-0.099$ $[-0.218,+0.003]$ \\
\bottomrule
\end{tabular}
\end{table}

\begin{table}[!htbp]
\centering
\caption{Defect-Size Stratification of ERA-Rail vs.\ Matcher by Within-Dataset Normalized Ground-Truth Area. Means and Paired 95\% CIs of the Difference Across Small/Mid/Large Tertiles; All $n=222$ Pixel-Mask Queries, With Ground-Truth Area Measured Directly From the Pixel Masks So That No Retrieval Miss Is Discarded.}
\label{tab:s_defect_size_stratification}
\footnotesize
\setlength{\tabcolsep}{6pt}
\begin{tabular}{@{}llrrrr@{}}
\toprule
Tertile & $n$ & \multicolumn{2}{c}{Dice ($\uparrow$)} & \multicolumn{2}{c}{Precision ($\uparrow$)} \\
\cmidrule(lr){3-4}\cmidrule(lr){5-6}
 & & ERA-Rail & Matcher & ERA-Rail & Matcher \\
\midrule
Small & 76 & 0.451 & 0.365 & 0.554 & 0.359 \\
 & & \multicolumn{2}{c}{$\Delta=+0.086$ $[-0.013,+0.190]$} & \multicolumn{2}{c}{$\Delta=+0.195$ $[+0.092,+0.304]$} \\
\addlinespace[2pt]
Mid & 71 & 0.404 & 0.418 & 0.556 & 0.432 \\
 & & \multicolumn{2}{c}{$\Delta=-0.013$ $[-0.108,+0.086]$} & \multicolumn{2}{c}{$\Delta=+0.124$ $[+0.011,+0.234]$} \\
\addlinespace[2pt]
Large & 75 & 0.477 & 0.567 & 0.722 & 0.610 \\
 & & \multicolumn{2}{c}{$\Delta=-0.089$ $[-0.175,+0.000]$} & \multicolumn{2}{c}{$\Delta=+0.113$ $[+0.025,+0.201]$} \\
\bottomrule
\end{tabular}
\end{table}

\begin{table}[!htbp]
\centering
\caption{Operating-Point Comparison of ERA-Rail and Matcher on $n=222$ Pixel-Mask Queries. Matcher Uses One Support Image and Multiple Candidate Masks; ``Anchor-Only'' Retains ERA-Rail's Whole-Image Candidate. Evidence-Only Adds the Six Evidence-Contrast Masks Certified When Anchor-Centred Candidates Are Disabled, Five of Which Survive Competing Anchor-Centred Groups in the Full Selector (Table~IV of the Main Text). Full ERA-Rail Decodes 18.3 Extra Region Hypotheses per Query on Average (Median 19.5; IQR 15--21; Range 9--21). Values Are Equal-Dataset Means Weighting All Five Pixel-Annotated Configurations Equally; Parentheses Report Paired Differences Against Matcher With 95\% Bootstrap CIs (100{,}000 Replicates, Seed 33091).}
\label{tab:s_budget_fairness}
\scriptsize
\setlength{\tabcolsep}{3pt}
\renewcommand{\arraystretch}{1.15}
\begin{tabular}{@{}lcccc@{}}
\toprule
Configuration & Dice $\uparrow$ & IoU $\uparrow$ & Precision $\uparrow$ & Recall $\uparrow$ \\
\midrule
Matcher & 0.449 & 0.368 & 0.466 & 0.757 \\
ERA-Rail anchor-only & \shortstack{0.422\\($\Delta{-0.027}$, $[-0.081,+0.029]$)} & \shortstack{0.335\\($\Delta{-0.033}$, $[-0.081,+0.016]$)} & \shortstack{0.546\\($\Delta{+0.080}$, $[+0.024,+0.137]$)} & \shortstack{0.640\\($\Delta{-0.117}$, $[-0.177,-0.053]$)} \\
+ evidence-contrast & \shortstack{0.428\\($\Delta{-0.021}$, $[-0.076,+0.036]$)} & \shortstack{0.341\\($\Delta{-0.027}$, $[-0.076,+0.023]$)} & \shortstack{0.541\\($\Delta{+0.075}$, $[+0.015,+0.137]$)} & \shortstack{0.640\\($\Delta{-0.117}$, $[-0.176,-0.055]$)} \\
ERA-Rail full & \shortstack{0.446\\($\Delta{-0.003}$, $[-0.060,+0.055]$)} & \shortstack{0.361\\($\Delta{-0.007}$, $[-0.057,+0.045]$)} & \shortstack{0.611\\($\Delta{+0.145}$, $[+0.085,+0.206]$)} & \shortstack{0.580\\($\Delta{-0.177}$, $[-0.238,-0.113]$)} \\
\bottomrule
\end{tabular}
\end{table}

\FloatBarrier
\section{Box-Only Roboflow Proxy Evaluation}
\label{sec:s_boxonly}

Table~\ref{tab:s_roboflow} reports the box-only Roboflow proxy metrics discussed in Section~V-C (RQ3) of the main text. The filled-rectangle reference and separate reporting policy follow Section~IV-D; every \method{} prediction on these two collections retains the whole-image anchor.

\begin{table}[!htbp]
\centering
\caption{Box-Only Roboflow Evaluation Using Filled Annotation Rectangles as Proxies. Values Assess Coarse Coverage Against the Rectangle Proxies Defined in the Reporting Policy. The First Six Rows in Each Block Require No Task-Specific Fit; Learned-Box SAM Is a Supervised Benchmark. Bold Denotes the Best Value Within Each Supervision Group.}
\label{tab:s_roboflow}
\footnotesize
\setlength{\tabcolsep}{6pt}
\begin{tabular}{@{}llrrrr@{}}
\toprule
Dataset & Method & Dice $\uparrow$ & IoU $\uparrow$ & Precision $\uparrow$ & Recall $\uparrow$ \\
\midrule
\multirow{7}{*}{Roboflow-8uiev}
 & Structured VLM box + SAM2 & 0.1843 & 0.1128 & 0.5009 & 0.1327 \\
 & SAA+ & 0.1568 & 0.0865 & 0.0992 & 0.5040 \\
 & NACLIP & 0.1722 & 0.1017 & 0.1694 & 0.4457 \\
 & PerSAM (CLIP-selected 1-shot) & 0.1635 & 0.0916 & 0.1078 & 0.4960 \\
 & Matcher (CLIP-selected 1-shot) & \textbf{0.3109} & \textbf{0.2006} & 0.3069 & \textbf{0.7483} \\
 & ERA-Rail & 0.2814 & 0.1729 & \textbf{0.8417} & 0.1741 \\
\cmidrule(lr){2-6}
 & Learned-box SAM ViT-L & \textbf{0.4161} & \textbf{0.2743} & \textbf{0.9338} & \textbf{0.2784} \\
\midrule
\multirow{7}{*}{Roboflow-q0ipx}
 & Structured VLM box + SAM2 & 0.5131 & 0.3853 & 0.7417 & 0.4191 \\
 & SAA+ & 0.2600 & 0.1900 & 0.3109 & 0.4728 \\
 & NACLIP & 0.1489 & 0.0931 & 0.2114 & 0.3187 \\
 & PerSAM (CLIP-selected 1-shot) & 0.1727 & 0.1171 & 0.2537 & \textbf{0.6675} \\
 & Matcher (CLIP-selected 1-shot) & 0.3798 & 0.2767 & 0.5150 & 0.4786 \\
 & ERA-Rail & \textbf{0.5754} & \textbf{0.4314} & \textbf{0.8344} & 0.5218 \\
\cmidrule(lr){2-6}
 & Learned-box SAM ViT-L & \textbf{0.6744} & \textbf{0.5180} & \textbf{0.8830} & \textbf{0.5685} \\
\midrule
\multirow{7}{*}{Equal-dataset mean}
 & Structured VLM box + SAM2 & 0.3487 & 0.2490 & 0.6213 & 0.2759 \\
 & SAA+ & 0.2084 & 0.1383 & 0.2051 & 0.4884 \\
 & NACLIP & 0.1605 & 0.0974 & 0.1904 & 0.3822 \\
 & PerSAM (CLIP-selected 1-shot) & 0.1681 & 0.1043 & 0.1808 & 0.5818 \\
 & Matcher (CLIP-selected 1-shot) & 0.3453 & 0.2386 & 0.4110 & \textbf{0.6135} \\
 & ERA-Rail & \textbf{0.4284} & \textbf{0.3022} & \textbf{0.8380} & 0.3479 \\
\cmidrule(lr){2-6}
 & Learned-box SAM ViT-L & \textbf{0.5453} & \textbf{0.3961} & \textbf{0.9084} & \textbf{0.4234} \\
\bottomrule
\end{tabular}
\end{table}

\section{Complete Official-Split Benchmark Specification}
\label{sec:s_benchmark}

Table~\ref{tab:s_data} tabulates the complete official-split benchmark summarized in Section~IV-A of the main text. Pixel masks are converted to minimum bounding boxes for evidence-bank storage; Roboflow boxes remain native. Rail400-NC3 and Rail400-NC8 share the same 80 test rasters and differ only in their reference masks.

\begin{table}[!htbp]
\centering
\caption{Complete Official-Split Benchmark Specification. Mask Annotations Are Converted to Evidence Boxes; Roboflow Boxes Remain Native. Rail400-NC3 and NC8 Share the Same 80 Image Rasters and Differ Only in Their Reference Masks.}
\label{tab:s_data}
\footnotesize
\setlength{\tabcolsep}{7pt}
\begin{tabular}{@{}lccrr@{}}
\toprule
Dataset & Query reference & Evidence annotation & Evidence & Queries \\
\midrule
RSDDs Type-I & Pixel mask & Mask $\rightarrow$ box & 54 & 13 \\
RSDDs Type-II & Pixel mask & Mask $\rightarrow$ box & 102 & 26 \\
Link & Pixel mask & Mask $\rightarrow$ box & 90 & 23 \\
Rail400-NC3 & Pixel mask & Mask $\rightarrow$ box & 319 & 80 \\
Rail400-NC8 & Pixel mask & Mask $\rightarrow$ box & 320 & 80 \\
Roboflow-8uiev & Rectangle proxy & Native box & 159 & 11 \\
Roboflow-q0ipx & Rectangle proxy & Native box & 145 & 36 \\
\midrule
Total & -- & -- & 1189 & 269 \\
\bottomrule
\end{tabular}
\end{table}

\section{Open-Source Repository and Interactive Demonstration Console}
\label{sec:s_code}

All frozen inference modules, conservative-selector code, paired-bootstrap scripts (100{,}000 replicates, seed~33091), predicate-family and online-routing replay scripts, Link four-VLM confound audit records, frozen manifests, and per-query CSV tables are publicly available at \url{https://github.com/FreddyDylan/ERA-Rail}. A self-contained interactive HTML inspection console illustrating retrieval, tiered reasoning records, independent multi-scale candidate masks, and fail-closed selection decisions is hosted online at \url{https://freddydylan.github.io/ERA-Rail/}.

\end{document}